%% file: main.tex
\documentclass[10pt,twocolumn,letterpaper]{article}

\usepackage[pagenumbers]{wacv} 
\usepackage{array}
\usepackage[table]{xcolor}
\usepackage{algorithm}
\usepackage{amsmath,amssymb,amsfonts}
\usepackage{algorithmic,tikz,pgfplots}
\usepackage{mathtools}
\usepackage{graphicx,color}
\usepackage{bm}
\usetikzlibrary{positioning,shapes,arrows,arrows.meta,fit,backgrounds,calc}
\usepackage[utf8]{inputenc}
\usepackage{makecell}
\usepackage{multirow}
\usepackage{adjustbox}
\usepackage{import}
\usepackage{xcolor}
\usepackage{fontawesome5}
\usepackage{textcomp}
\usepackage{booktabs,relsize}
\usepackage{anyfontsize}
\usepackage{tikz}
\usepackage{pgfplots}
\usepackage{lipsum}
\usepgfplotslibrary{colormaps}
\pgfplotsset{compat=1.18}

\definecolor{wacvblue}{rgb}{0.21,0.49,0.74}
\usepackage[pagebackref,breaklinks,colorlinks,allcolors=wacvblue]{hyperref}

\def\wacvPaperID{2096} 
\def\confName{WACV}
\def\confYear{2027}

\definecolor{SAMpurple}{RGB}{128,0,180}
\definecolor{SAMorange}{RGB}{230,120,0}

\title{Efficient Multi-View 3D Perception by Dynamic Layer Selection (\texttt{DLS3D})}

\author{
Danish Nazir$^{1,2}$, Muhammad Haris Bin Amir$^{1}$, Lucas Görnhardt$^{2}$,\\
Jan Piewek$^{1}$, Thorsten Bagdonat$^{1}$, Tim Fingscheidt$^{2}$\\
$^{1}$Group Innovation, Volkswagen AG, Wolfsburg, Germany\\
$^{2}$Institute for Communications Technology, TU Braunschweig, Braunschweig, Germany\\
{\tt\small firstname.lastname@volkswagen.de \quad firstname.lastname@tu-bs.de}
}

\begin{document}
\maketitle
\input{sec/0_abstract}

\input{sec/1_intro}

\input{sec/2_related_works}

\input{sec/3_methods}
\input{sec/4_experimental_setup}
\input{sec/5_results}

\input{sec/6_conclusions}

{
    \small
    \bibliographystyle{ieeenat_fullname}
    \bibliography{main}
}

\end{document}

%% file: sec/0_abstract.tex
\begin{abstract}

Multi-view three-dimensional (3D) perception plays a central role in robotics and automated driving. In automated driving systems, it includes core 3D tasks such as 3D object detection and bird's-eye-view (BEV) semantic segmentation. Recent multi-view 3D perception methods increasingly adopt large-scale pre-trained vision transformer (ViT)-based foundation models as backbones for image feature extraction, but their high computational complexity limits deployment. To address this problem, state-of-the-art (SOTA) methods for efficient 3D perception employ various token selection strategies during training and inference to reduce the input sequence length for the ViT backbone layers. However, these strategies provide limited efficiency gains, as all layers of the ViT backbone are retained during inference. To further improve efficiency, we look beyond token-level reduction and analyze the learned feature representations across ViT backbone layers, revealing substantial layer-wise redundancies. Accordingly, in this work, we propose a similarity-aware dynamic layer selection method \texttt{DLS3D} that selects task-relevant layers during inference to accelerate multi-view 3D perception methods. For multi-view 3D object detection, across three methods, \texttt{DLS3D} decreases active parameters by $34\%\ldots42\%$, GFLOPs by $9\%\ldots22\%$, and inference latency (on an \texttt{NVIDIA-GV100} GPU) by $19\%\ldots22\%$ across NuScenes and Argoverse 2 datasets, while being on-par with SOTA token selection methods w.r.t.\ typical metrics. Similarly, for BEV segmentation, it decreases active parameters by $27\%$ and inference latency by $24\%$ on NuScenes, while being on-par w.r.t.\ mean intersection over union.

\end{abstract}

%% file: sec/1_intro.tex
\section{Introduction}
\label{sec:intro}

\begin{figure}[t!]
  \hspace{1.7em}
  \resizebox{0.82\linewidth}{!}{\input{CKA_Plots/EVA_ViT_L/eva_vit_l_mean_plot}}
    \caption{\textbf{Pairwise centered kernel alignment \cite{cka} similarity} between the output feature representations of all the layers of the \texttt{EVA-02-L} \cite{fang2024eva} image encoder integrated into \texttt{PETRv2} \cite{liu2023petrv2}, computed on $\mathcal{D}^{\mathrm{val}}_{\mathrm{NS}}$ at an input resolution of $320\times800$. The high representational similarity among deeper layers reveals substantial redundancies that can be eliminated to improve inference efficiency.}
    \label{fig:mean_cka_plot}
\end{figure}
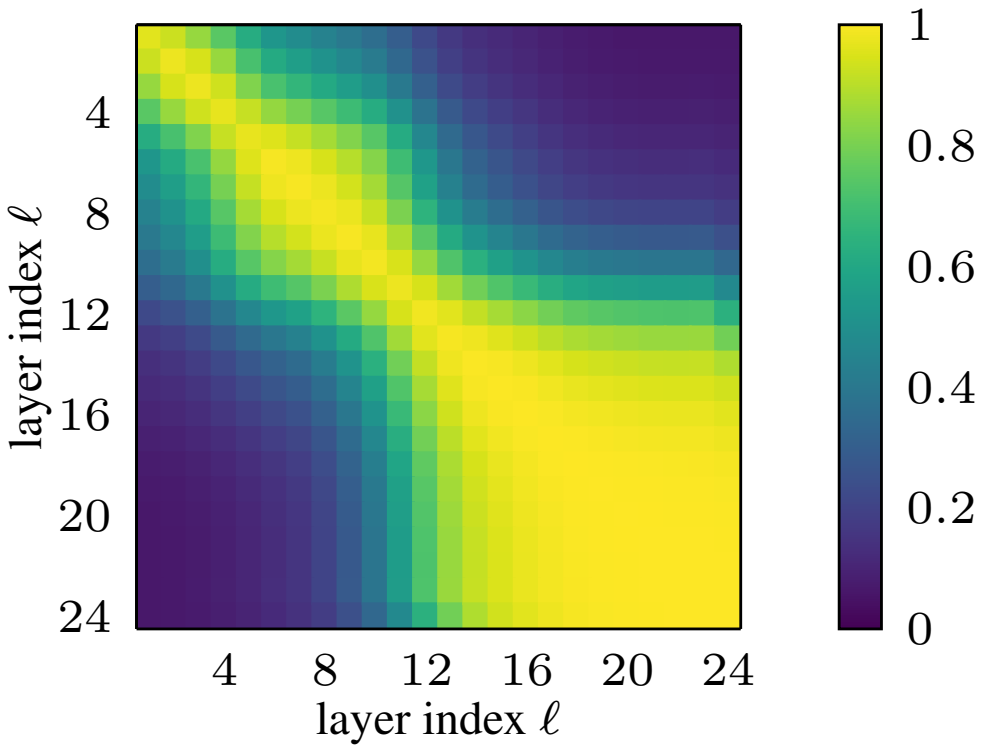

Three-dimensional (3D) perception from multiple calibrated camera views (multi-view) is a fundamental component of robotics and autonomous driving systems \cite{bevformerv1,liu2023petrv2}. In autonomous driving, multi-view 3D perception includes key tasks such as 3D object detection and bird's-eye-view (BEV) semantic segmentation \cite{bevformerv1,liu2023petrv2}, which support both object-level localization and scene-level understanding of the surrounding environment. For multi-view 3D object detection, recent methods \cite{detr3d,petr,liu2023petrv2,sparse4d,sparsebev,raydn,hou2024open,chen2025m3net} are dominated by sparse-query-based architectures, which employ a set of learnable object queries that directly attend to multi-view image features to predict 3D objects. Similarly, sparse-query-based architectures have been applied to multi-view BEV semantic segmentation \cite{liu2023petrv2,chen2025m3net}, where map queries are employed to aggregate multi-view image features and estimate the semantic layout of the surrounding environment. However, since sparse-query-based architectures aggregate information from multi-view image features, their performance strongly depends on the quality of these features.

To obtain stronger multi-view image features, recent approaches \cite{hou2024open,raydn,streampetr} employ large-scale pre-trained vision transformer (ViT)-based foundation models as image encoders due to their strong representation learning capabilities across many vision tasks \cite{nazirjd}. However, such ViT-based foundation models have higher computational complexity and dominate the overall inference time of both multi-view 3D object detection and BEV segmentation methods. To address this problem, existing state-of-the-art (SOTA) methods for efficient multi-view 3D object detection~\cite{toc3D,nazir2026efficient,sepatch} employ various image feature token selection strategies during training and inference to reduce the input sequence length of the ViT backbone layers. Although such approaches improve the efficiency vs.\ performance trade-off, they achieve limited efficiency gains because all layers of the ViT backbone are still executed during inference. Therefore, we look beyond token-level reduction 
and analyze the layer-wise redundancy in ViT backbones. For this analysis, as shown in Fig.\ \ref{fig:mean_cka_plot}, we compute the pairwise centered kernel alignment \cite{cka} similarity between the output representations of all \texttt{EVA-02-L} \cite{fang2024eva} backbone layers integrated into the multi-view 3D perception method \texttt{PETRv2} \cite{liu2023petrv2}. The early-to-middle layers exhibit more distinct output feature representations, whereas the deeper layers show high pairwise representational similarity, revealing substantial layer-wise redundancy that can be eliminated to improve inference efficiency.

Although the SOTA layer selection method \texttt{SGLA}~\cite{sglatrack} for 2D object tracking exploits such layer-wise redundancy in ViT backbones, it employs independent $\operatorname{sigmoid}$-based gating, which does not explicitly model the relative ranking among deeper layers and suffers from gradient saturation when adapted to multi-view 3D perception methods, resulting in suboptimal layer selection. Motivated by the observed deeper-layer redundancy and \texttt{SGLA} limitations, we propose a similarity-aware dynamic layer selection method \texttt{DLS3D}, formulating deeper-layer selection as a relative-ranking problem through $\operatorname{softmax}$ to avoid gradient saturation and accelerate multi-view 3D perception methods.

Our contributions with this work on efficient multi-view 3D perception are threefold. First, we propose a similarity-aware dynamic layer selection method \texttt{DLS3D} that learns relative ranking among deeper layers while avoiding gradient saturation \textit{during training} of multi-view 3D perception methods. Second, \texttt{DLS3D} dynamically selects and executes only task-relevant deeper layers \textit{during inference}, eliminating redundant computations to accelerate multi-view 3D perception methods. Third, we validate the effectiveness of \texttt{DLS3D} on two multi-view 3D perception tasks, including 3D object detection and BEV semantic segmentation.

%% file: CKA_Plots/EVA_ViT_L/eva_vit_l_mean_plot.tex
\begin{tikzpicture}
\begin{axis}[
    name=iter1_mean,
    width=3cm,
    height=3cm,
    scale only axis,
    view={0}{90},
    colormap/viridis,
    colorbar,
    colorbar style={
        width=2.1mm,
        ytick={{0},{0.2},{0.4},{0.6},{0.8},{1}},
        yticklabel style={font=\fontsize{6.7}{8.7}\selectfont},
        tick style={draw=none},
        ylabel style={font=\fontsize{6.7}{8.7}\selectfont},
    },
    point meta min=0,
    point meta max=1,
    y dir=reverse,
    xlabel={layer index $\ell$},
    ylabel={layer index $\ell$},
    xtick={3,7,11,15,19,23}, 
    xticklabels={${4}$,${8}$,${12}$,${16}$,${20}$,${24}$},
    ytick={3,7,11,15,19,23}, 
    yticklabels={${4}$,${8}$,${12}$,${16}$,${20}$,${24}$},
    xmin=-0.5,
    xmax=23.5,
    ymin=-0.5,
    ymax=23.5,
    xtick style={draw=none},
    ytick style={draw=none},
    tick label style={font=\fontsize{6.7}{8.7}\selectfont,color=black},
    label style={font=\fontsize{6.7}{8.7}\selectfont},
    xlabel style={yshift=4.5pt},
    ylabel style={yshift=-6pt},
    axis equal image,
]
\addplot3[
    matrix plot*,
    mesh/cols=24,
    mesh/rows=24,
    point meta=explicit,
    shader=flat,
] table[
    x index=0,
    y index=1,
    meta index=2,
] {CKA_Plots/csv_files/petrv2_mean_iter_6018.csv};

\end{axis}
\end{tikzpicture}

%% file: sec/2_related_works.tex
\section{Related Works}
\label{sec:related_works}

This section provides an overview of multi-view 3D perception, followed by a discussion of efficient ViT-based image encoders for multi-view 3D object perception.

\noindent \textbf{Multi-View 3D Perception}: For autonomous driving systems, multi-view 3D perception is a core task that includes both multi-view 3D object detection and BEV semantic segmentation \cite{liu2023petrv2,bevformerv1}. For multi-view 3D object detection, earlier works \cite{liftspatshoot,bevformerv1, bevformerv2,BEVdet,BEVDepth,Solofusion} construct a unified \textit{dense BEV grid representation} from the multi-view image features, which is utilized for 3D object detection. However, due to the dense BEV grid construction, such methods incur high computational complexity and GPU memory footprint. To address this issue, recent methods \cite{detr3d,petr,liu2023petrv2,sparse4d,sparsebev,raydn,hou2024open,chen2025m3net} follow a \textit{sparse-query-based} architecture, which \textit{do not} construct dense BEV grid representations, but employ a sparse set of learnable 3D object queries that directly attend to the multi-view image features to reduce computational complexity and GPU memory footprint, while achieving better performance than dense BEV-based methods. Similarly, for multi-view BEV semantic segmentation, recent methods \cite{liu2023petrv2,chen2025m3net} increasingly adopt sparse-query-based architectures, where learnable map queries are employed to model scene-level semantics and generate BEV semantic segmentation.

Since the respective queries of \textit{sparse-query-based} methods~\cite{detr3d,petr,liu2023petrv2,sparse4d,sparsebev,raydn,hou2024open,chen2025m3net} directly attend to multi-view image features, the quality of such features becomes vital to their performance~\cite{nazir2026efficient,toc3D}. Accordingly, the utilization of large-scale pre-trained ViT-based image encoders~\cite{sam,fang2024eva} has increased significantly, enabling sparse-query-based approaches~\cite{streampetr,hou2024open,petr,liu2023petrv2} to achieve strong performance on standard benchmarks. However, ViT-based image encoders have high computational complexity~\cite{dosovitskiy2020image} and dominate the total runtime of sparse-query-based multi-view 3D perception methods. To address this bottleneck, in this work, we focus on improving the efficiency of ViT-based image encoders in multi-view 3D perception, while maintaining competitive detection and segmentation performance.

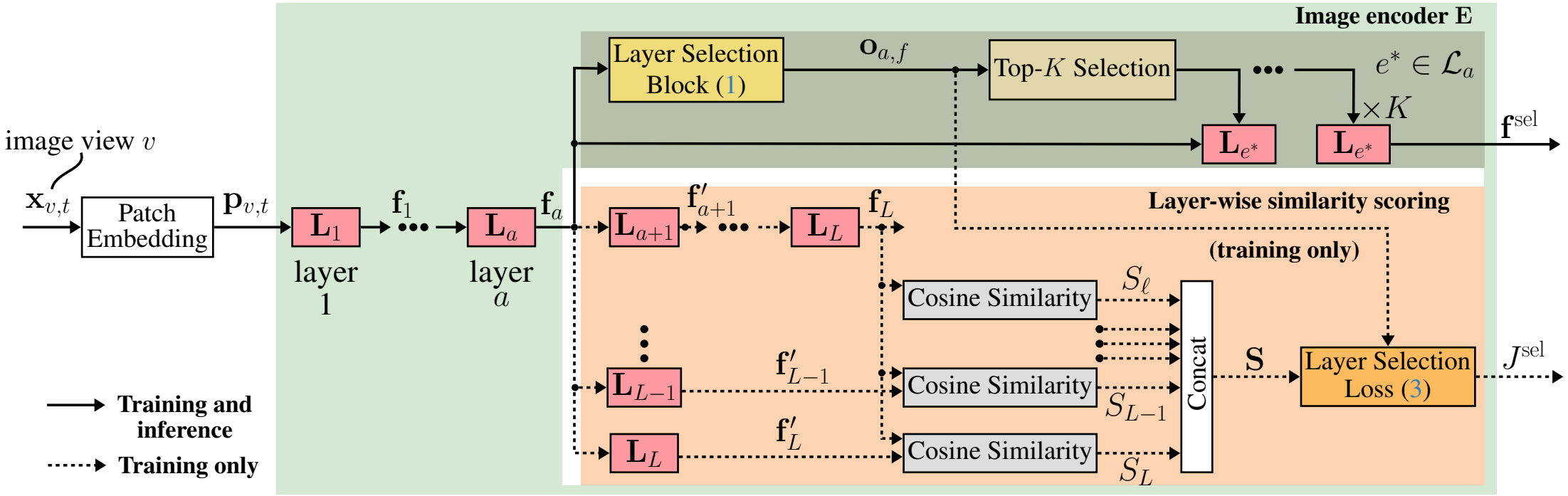
\begin{figure*}[t!]
  \hspace{-0.2em}
  \resizebox{0.88\linewidth}{!}{\input{Figures/layer_skipping_main}}
    \caption{\textbf{Our proposed \texttt{DLS3D} method} for the view-individual ViT-based image encoder $\mathbf{E}$ in multi-view 3D perception. The architecture of our proposed layer selection block is detailed in Fig.\ \ref{fig:layer_select_and_loss}(a), while our proposed layer selection loss is detailed in Fig.\ \ref{fig:layer_select_and_loss}(b).}
    \label{fig:layer_selection_architecture}
\end{figure*}

\noindent \textbf{Efficient ViT-Based Image Encoders for Multi-View 3D Perception}: Due to their ability to model long-range dependencies through self-attention, vision transformers (ViTs) have become widely used in various computer vision tasks such as image classification \cite{deng2009imagenet} and semantic segmentation \cite{nazirjd,houben2022inspect}. However, self-attention has high computational complexity, as it scales quadratically with the number of image tokens (sequence length). To reduce the computational complexity, recent multi-view 3D object detection methods~\cite{streampetr,raydn,sparse4d,hou2024open} adopt a shifted window-based self-attention~\cite{liu2021swin} mechanism in the ViT-based image encoder. Nevertheless, these image encoders still operate on all image tokens, even though a large number of tokens is irrelevant for the downstream task~\cite{nazir2026efficient,toc3D,sepatch}.

To further reduce the computational complexity of the ViT-based image encoders, current SOTA methods for efficient multi-view 3D object detection \cite{toc3D,nazir2026efficient,sepatch} introduce various image feature token selection strategies to reduce the input sequence length of the self-attention mechanism. \texttt{ToC3D} \cite{toc3D} employs a set of learnable motion queries based on ego-motion to select the relevant image feature tokens for multi-view 3D object detection. However, it needs precise ego-motion estimation and employs fixed layer-individual tokens selection ratios, resulting in limited efficiency gains. \texttt{TC} \cite{nazir2026efficient} simplifies \texttt{ToC3D} by removing the ego-motion queries estimation and introducing a dynamic layer-individual token selection method to further increase the efficiency. Further, \texttt{SEPatch3D} \cite{sepatch} reduces the number of tokens by using learnable dynamic patch sizes for image encoders. 

Although token selection methods \cite{nazir2026efficient,toc3D,sepatch} improve the efficiency vs.\ performance trade-off, their gains remain limited because all ViT backbone layers are still executed during inference. Beyond token reduction, \texttt{SGLA}~\cite{sglatrack} exploits layer-wise redundancy in ViT backbones for 2D object tracking but independently gates deeper layers using $\operatorname{sigmoid}$, resulting in suboptimal layer selection. Further, it also suffers from gradient saturation when adapted to multi-view 3D perception. To address these limitations, we propose a similarity-aware dynamic layer selection method, \texttt{DLS3D}, which formulates deeper-layer selection as a relative-ranking problem through $\operatorname{softmax}$ and dynamically selects task-relevant deeper layers during inference to further improve the efficiency vs.\ performance trade-off. Note that, unlike earlier works~\cite{toc3D,nazir2026efficient,sepatch}, which evaluate their methods \textit{only} on multi-view 3D object detection, we additionally evaluate our approach on multi-view BEV semantic segmentation to demonstrate generalization across different multi-view 3D perception tasks.





%% file: Figures/layer_skipping_main.tex




 \definecolor{encoder_decoder}{RGB}{213, 232, 212}
\definecolor{conv}{RGB}{255, 255, 255}
\definecolor{layer_color}{RGB}{252, 153, 161}
\definecolor{cosine_sim_box}{RGB}{253, 211, 177}
\definecolor{cosine_sim}{RGB}{221, 221, 221}
\definecolor{sim_scores}{RGB}{189, 230, 241}
 \definecolor{layer}{RGB}{173, 182, 162}
\definecolor{layer_selection_box}{RGB}{183,192,171}
\definecolor{layer_selection}{RGB}{240, 220, 120}
\definecolor{topk}{RGB}{226, 215, 170}
\definecolor{softmax}{RGB}{253, 187, 93}
\definecolor{block}{RGB}{204, 255, 203}
\definecolor{kl_divergence}{RGB}{229,219,186}
\definecolor{query_color}{RGB}{0, 132, 194}
\definecolor{key_color}{RGB}{199,199, 199}
\definecolor{value_color}{RGB}{0, 132, 194} 
\definecolor{token_compensator}{RGB}{187,219,237}

\tikzstyle{process} = [rectangle,minimum width=5cm, minimum height=1cm, text
centered, draw=black, text=black,line width = 1pt, fill=conv]
 \tikzstyle{arrow} = [-Triangle, line width=2.0pt]
  \tikzstyle{arrow_wohead} = [line width=2.0pt]
 \tikzstyle{arrow_dashed} = [-Triangle, dashed, line width=2.0pt]
 \tikzstyle{label} = [text width= 0.2cm, align=center]
 \tikzstyle{waypoint}=[fill,circle,minimum size=5.5pt,inner sep=0pt]

\tikzstyle{data} = [
    draw, 
    cylinder, 
    line width=1pt, 
    shape border rotate=90,
    cylinder uses custom fill, 
    aspect=0.17,
    cylinder body fill=white,
    cylinder end fill=white,
    minimum height=15pt,
    minimum width=30pt,
    outer sep=0pt, 
    inner sep=4pt,
    align=center
]
\newcommand{\CircularPlus}{
  \tikz[baseline=0.25ex,  scale=0.25]{
    \draw[thick,line width=1] (-0.5,0) -- (0.5,0);  
    \draw[thick,line width=1] (0,-0.5) -- (0,0.5);  
  }
}
 \newcommand{\CircularCross}{
 	\tikz[baseline=0.25ex, line width=1, scale=0.25]{
        	\draw[thick] (-0.5,-0.5) -- (0.5,0.5); 
        	\draw[thick] (-0.5,0.5) -- (0.5,-0.5); 
	}
}

    \newcommand{\CircularOdot}{
  \tikz[baseline=0.25ex, scale=0.25]{
    \draw[line width=0.5] (0,0) circle (1);
    \fill (0,0) circle (0.2);
  }
}



\begin{tikzpicture}[node distance = 1.5cm,font=\fontsize{20.5}{22.5}\selectfont]

\coordinate (left_origin) at (-18.4,0);
\coordinate (right_origin) at (1.3,-0.35);

\node (layer) [ rectangle, minimum width=33.5cm, minimum height=13.5cm,  line width=0pt,draw=none, fill=none,yshift=0cm,fill=encoder_decoder] at (left_origin)    {};

\node (layer_label) [minimum width=3.2cm,xshift=-3.1cm,yshift=-0.4cm, minimum height=0.9cm,font=\fontsize{19}{21}\selectfont] at (layer.north east)  {\shortstack{\textbf{Image encoder} $\mathbf{E}$ }};

\node (l1) [process, xshift=-1.1cm, yshift=0.6cm, minimum width=1.85cm, minimum height=1.05cm,right=of layer.west, line width=1.5pt,font=\fontsize{25}{27}\selectfont, fill=layer_color]   {$\mathbf{L}_1$};
\node (l1_label) [xshift=-0.0cm, yshift=1.3cm, below=of l1, line width=1.5pt,font=\fontsize{25}{27}\selectfont]   {{\shortstack{layer \\ 1}}};

\node (patch_embedding) [process, xshift=-3.4cm, line width=1.5pt, yshift=0cm,  minimum width=3.6cm, minimum height=0.95cm,left of=l1,fill=none]   {\shortstack{ \\ [-0.09em]  \text{Patch} \\ [0.15em] {Embedding}  }};

\node (training_and_inference_label) [minimum width=3.2cm,xshift=-0.8cm,yshift=-4.35cm, minimum height=0.9cm,font=\fontsize{19}{21}\selectfont] at (patch_embedding.south east)  {\shortstack{\textbf{Training and} \\ \textbf{inference}  }};

\draw[arrow] ($([xshift=-1.8cm,yshift=-0.4cm]training_and_inference_label.north west)$)  to node[midway, right, font=\Large] {}  ($([xshift=-0.2cm,yshift=-0.4cm]training_and_inference_label.north west)$);

 \node (training_only_label) [minimum width=3.2cm,xshift=-0.7cm,yshift=-5.75cm, minimum height=0.9cm,font=\fontsize{19}{21}\selectfont] at (patch_embedding.south east)  {\shortstack{\textbf{Training only}}};

\draw[arrow_dashed] ($([xshift=-1.8cm,yshift=-0.4cm]training_only_label.north west)$)  to node[midway, right, font=\Large] {}  ($([xshift=-0.2cm,yshift=-0.4cm]training_only_label.north west)$);

\draw[-,line width=2.0pt,font=\fontsize{22}{24}\selectfont] ($([xshift=-0.8cm,yshift=0.2cm]patch_embedding.north west)$) to[out=80, in=-70] node[pos=0.8, above] {image view $v$} ++(0.8,1.0);

\node (dot1)[circle, fill=black, xshift=0.6cm, minimum size=2.2mm, inner sep=0pt,right of=l1] {};
\node (dot1_label) [xshift=-0.0cm, yshift=-1.5cm, above=of dot1, line width=1.5pt,font=\fontsize{25.5}{27.5}\selectfont]   {{$\mathbf{f}_{1}$}};

\node (dot2)[circle, fill=black,  xshift=-1.2cm,minimum size=2.2mm, inner sep=0pt,right of=dot1] {};
\node (dot3)[circle, fill=black,  xshift=-1.2cm,minimum size=2.2mm, inner sep=0pt,right of=dot2] {};

\node (l12) [process, xshift=-0.45cm, yshift=0cm, minimum width=1.85cm, minimum height=1.05cm,right=of dot3, line width=1.5pt,font=\fontsize{25}{27}\selectfont,fill=layer_color]   {{$\mathbf{L}_{a}$}};

\node (l12_label) [xshift=-0.0cm, yshift=1.3cm, below=of l12, line width=1.5pt,font=\fontsize{25}{27}\selectfont]   {{\shortstack{layer \\ $a$}}};


\node (border) [draw, rectangle, minimum width=25.3cm, minimum height=8.71cm, line width=1pt, draw=none, fill=white, anchor=north,xshift=3.74cm, yshift=2.25cm] at (layer.center)  {};

\node (cosine_similarity_box) [draw, rectangle, minimum width=24.8cm, minimum height=8.2cm, line width=1pt, draw=none, fill=cosine_sim_box, anchor=north,xshift=4.cm, yshift=1.73cm] at (layer.center)  {};

\node (cosine_similarity_label) [minimum width=3.2cm,xshift=-5.1cm,yshift=-0.46cm, minimum height=0.9cm,font=\fontsize{19}{21}\selectfont] at (cosine_similarity_box.north east)  {\shortstack{\textbf{Layer-wise similarity scoring}  }};

\node (training_only_label) [minimum width=3.2cm,xshift=-5.5cm,yshift=-1.8cm, minimum height=0.9cm,font=\fontsize{19}{21}\selectfont] at (cosine_similarity_box.north east)  {\shortstack{\textbf{(training only)}  }};

\node (l13) [process, xshift=0.5cm, yshift=0cm,minimum width=1.85cm, minimum height=1.05cm,right=of l12, line width=1.5pt,font=\fontsize{25}{27}\selectfont,fill=layer_color]   {{$\mathbf{L}_{a+1}$}};

\node (dot4)[circle, fill=black, xshift=0.65cm, minimum size=2.2mm, inner sep=0pt,right of=l13] {};
\node (dot5)[circle, fill=black,  xshift=-1.2cm,minimum size=2.2mm, inner sep=0pt,right of=dot4] {};
\node (dot6)[circle, fill=black,  xshift=-1.2cm,minimum size=2.2mm, inner sep=0pt,right of=dot5] {};

\node (way_c)[waypoint] [xshift=0.15cm,yshift=0.0cm]  at (l13.east) {};

\node (dot7)[circle, fill=black, xshift=-0.0cm, yshift=-2.1cm, minimum size=2.2mm, inner sep=0pt,below of=l13] {};
\node (dot8)[circle, fill=black,  xshift=0cm,yshift=1.9cm,minimum size=2.2mm, inner sep=0pt,below of=dot7] {};
\node (dot9)[circle, fill=black,  xshift=0cm,yshift=1.9cm,minimum size=2.2mm, inner sep=0pt,below of=dot8] {};

\node (dot7_concat)[circle, fill=black, xshift=11.0cm, yshift=0.0cm, minimum size=2.2mm, inner sep=0pt,right of=dot7] {};
\node (dot8_concat)[circle, fill=black,  xshift=11.0cm,yshift=0cm,minimum size=2.2mm, inner sep=0pt,right of=dot8] {};
\node (dot9_concat)[circle, fill=black,  xshift=11.0cm,yshift=0cm,minimum size=2.2mm, inner sep=0pt,right of=dot9] {};

\node (layer_similarity_box) [draw, rectangle, minimum width=24.8cm, minimum height=3.75cm, line width=1pt, draw=none, fill=layer_selection_box, anchor=north,xshift=4.0cm, yshift=-0.75cm] at (layer.north)  {};

\node (selection_module) [process, xshift=1.43cm, line width=1.5pt, yshift=2.82cm,  minimum width=4.7cm, minimum height=0.95cm,above of=l13,fill=layer_selection]   {\shortstack{ \\ [-0.09em]  \text{Layer Selection} \\ [0.15em] {Block (\ref{eq:output})}  }};

\node (topk) [process, xshift=9.1cm,yshift=0.0cm, minimum width=5.1cm, minimum height=1.63cm,inner sep=0,line width=1.5pt,fill=topk, right of=selection_module]   {\text{Top}-$K$ \text{Selection}};

\node (dot10_topk)[circle, fill=black, xshift=3.3cm, minimum size=2.2mm, inner sep=0pt,right of=topk] {};
\node (dot11_topk)[circle, fill=black,  xshift=-1.2cm,minimum size=2.2mm, inner sep=0pt,right of=dot10_topk] {};
\node (dot12_topk)[circle, fill=black,  xshift=-1.2cm,minimum size=2.2mm, inner sep=0pt,right of=dot11_topk] {};

\node (l13_topk) [process, xshift=4.3cm, yshift=0.85cm,minimum width=2.0cm, minimum height=1.05cm,below=of topk, line width=1.5pt,font=\fontsize{25}{27}\selectfont,fill=layer_color]   {{$\mathbf{L}_{e^*}$}};

\node (l13_topk_2) [process, xshift=-0.415cm, yshift=0.0cm,minimum width=2.0cm, minimum height=1.05cm,right=of l13_topk, line width=1.5pt,font=\fontsize{25}{27}\selectfont,fill=layer_color]   {{$\mathbf{L}_{e^*}$}};

\node (dot1_label) [xshift=0.9cm, yshift=-1.55cm, above=of l13_topk_2, line width=1.5pt,font=\fontsize{25}{27}\selectfont]   {{$\times K$}};

\node (dot2_label) [xshift=1.97cm, yshift=-0.37cm, above=of l13_topk_2, line width=1.5pt,font=\fontsize{25}{27}\selectfont]   {{$e^{\ast}\in \mathcal{L}_a$}};





\node (way)[waypoint] [xshift=1.05cm,yshift=0.0cm]  at (l12.east) {}; 

\node (way_topk)[waypoint] [xshift=1.05cm,yshift=2.3cm]  at (l12.east) {};

\node (l24) [process, xshift=-0.35cm, yshift=0cm, minimum width=1.85cm, minimum height=1.05cm,right=of dot6, line width=1.5pt,font=\fontsize{25}{27}\selectfont,fill=layer_color]   {\shortstack{$\mathbf{L}_{L}$}};

\node (way2)[waypoint] [xshift=0.6cm,yshift=0.0cm]  at (l24.east) {}; 

\node (way2_cos)[waypoint] [xshift=0.6cm,yshift=-4.0cm]  at (l24.east) {}; 

\node (way3)[waypoint] [xshift=0.6cm,yshift=-1.6cm]  at (l24.east) {}; 



\node (cosine_similarity) [process, xshift=4.8cm, line width=1.5pt, yshift=-0.5cm,  minimum width=3.2cm, minimum height=1.05cm,below of=l24,fill=cosine_sim]   { \text{Cosine Similarity}  };

\node (l23_2) [process, xshift=0cm, yshift=-1.8cm, minimum width=1.85cm, minimum height=1.05cm,below=of l13, line width=1.5pt,font=\fontsize{25}{27}\selectfont,fill=layer_color]   {\shortstack{$\mathbf{L}_{L-1}$}};

\node (way_l_1)[waypoint] [xshift=-0.4cm,yshift=0cm,left of=l23_2]  {}; 

\node (cosine_similarity_3) [process, xshift=8.27cm, line width=1.5pt, yshift=0.0cm,  minimum width=3.2cm, minimum height=1.05cm,right of=l23_2,fill=cosine_sim]   {\text{Cosine Similarity} };

\node (l24_2) [process, xshift=0cm, yshift=0.8cm, minimum width=1.85cm, minimum height=1.05cm,below=of l23_2, line width=1.5pt,font=\fontsize{25}{27}\selectfont,fill=layer_color]   {\shortstack{$\mathbf{L}_{L}$}};


\node (way4)[waypoint] [xshift=4.7cm,yshift=0.0cm]  at (selection_module.east) {}; 

\node (cosine_similarity_2) [process, xshift=8.27cm, line width=1.5pt, yshift=0.0cm,  minimum width=3.2cm, minimum height=1.05cm,right of=l24_2,fill=cosine_sim]   {\text{Cosine Similarity}  };

\node (similarity_scores) [ process, xshift=3.9cm, line width=1.5pt, yshift=2.1cm, minimum width=0.85cm, minimum height=5.25cm, right of=cosine_similarity_2, fill=white ] {\rotatebox{90}{ \text{Concat}}};

 \node (layer_selection_loss) [process, xshift=3.75cm, line width=1.5pt, yshift=0cm,
 minimum width=4.45cm, minimum height=1.61cm,right of=similarity_scores,fill=softmax]
 {\shortstack{Layer Selection\\Loss (\ref{eq:total})}};



\draw[arrow] ($([xshift=0cm]patch_embedding.west)+(-1.6cm,0)$)  to node[midway, xshift=-0.1cm, yshift=0.6cm,font=\fontsize{25.25}{27.5}\selectfont] {$\mathbf{x}_{v,t}$}  (patch_embedding.west);

\draw[arrow] (patch_embedding)  to node[midway, xshift=-0.18cm, yshift=0.6cm,font=\fontsize{25.5}{27.5}\selectfont] {$\mathbf{p}_{v,t}$}  (l1.west);

\draw[arrow] (l1)  to node[midway, xshift=-0.05cm, yshift=0.6cm,font=\fontsize{25.5}{27.5}\selectfont] {}  ($([xshift=-0.2cm]dot1.west)$);

\draw[arrow] ($([xshift=0.2cm]dot3.east)$)  to node[midway, xshift=-0.05cm, yshift=0.6cm,font=\fontsize{25.5}{27.5}\selectfont] {}  (l12.west);

\draw[arrow] (way_topk)  to node[midway, xshift=-0.05cm, yshift=0.6cm,font=\fontsize{25.5}{27.5}\selectfont] {}  (l13_topk.west);

\draw[arrow_wohead] (l12)  to node[midway, xshift=-0.04cm, yshift=0.6cm,font=\fontsize{25.5}{27.5}\selectfont] {$\mathbf{f}_a$}  (way);

\draw[arrow_dashed] (way)  to node[midway, xshift=-0.25cm, yshift=0.6cm,font=\fontsize{25.5}{27.5}\selectfont] {}  (l13);

\draw[arrow_dashed] (way_l_1)  to node[midway, xshift=-0.25cm, yshift=0.6cm,font=\fontsize{25.5}{27.5}\selectfont] {}  (l23_2);

\draw[arrow_dashed] (l13)  to node[midway, xshift=0.5cm, yshift=0.75cm,font=\fontsize{25.5}{27.5}\selectfont] {$\mathbf{f}^{\prime}_{a+1}$}    ($([xshift=-0.3cm]dot4.west)$);

\draw[arrow_dashed] ($([xshift=0.5cm]dot6.west)$)  to node[midway, xshift=-0.03cm, yshift=0.65cm,font=\fontsize{25.5}{27.5}\selectfont] {}    (l24);

 \draw[arrow_dashed] (l24)  to node[midway, xshift=-0.03cm, yshift=0.65cm,font=\fontsize{25.5}{27.5}\selectfont] {$\mathbf{f}_{L}$}  ($([xshift=0cm]l24.east)+(1.23cm,0)$);

\draw[arrow_dashed] (way2)  to node[midway, xshift=-0.65cm, yshift=0.1cm,font=\fontsize{25.5}{27.5}\selectfont] {}   ++(0,-5.8)  --++(0,0) --  ($([yshift=0.4cm]cosine_similarity_2.west)$);

\draw[arrow_dashed] (way2_cos)  to node[midway, xshift=-0.65cm, yshift=0.1cm,font=\fontsize{25.5}{27.5}\selectfont] {}   ++(0,0.0)  --++(0,0) --  ($([yshift=0.4cm]cosine_similarity_3.west)$);

\draw[arrow_dashed] (way3)  to node[midway, xshift=0.55cm, yshift=0.3cm,font=\fontsize{25.5}{27.5}\selectfont] {}   ++(0,0)  --++(0.0,0) --   ($([yshift=0.4cm]cosine_similarity.west)$);

\draw[arrow_dashed] ($([yshift=-0.1cm]l24_2.east)$)  to node[midway, xshift=-0.05cm, yshift=0.65cm,font=\fontsize{25.5}{27.5}\selectfont] {$\mathbf{f}^{\prime}_{L}$}   ($([yshift=-0.1cm]cosine_similarity_2.west)$);

\draw[arrow_dashed] ($([yshift=-0.1cm]l23_2.east)$)  to node[midway, xshift=0.29cm, yshift=0.65cm,font=\fontsize{25.5}{27.5}\selectfont] {$\mathbf{f}^{\prime}_{L-1}$}   ($([yshift=-0.1cm]cosine_similarity_3.west)$);


 \draw [arrow] (way) to  node[midway, xshift=-1.45cm, yshift=0.05cm,font=\fontsize{25.5}{27.5}\selectfont]  {}  ++(0,4.37) -- (selection_module);

\draw [arrow_dashed] (way) to  node[midway, xshift=-1.45cm, yshift=0.05cm,font=\fontsize{25.5}{27.5}\selectfont]  {}  ++(0,-6.2) -- (l24_2);

\draw [arrow_dashed] (cosine_similarity.east) to  node[midway, xshift=-0.08cm, yshift=0.55cm,font=\fontsize{25.5}{27.5}\selectfont]  {$S_\ell$}  ($([xshift=0cm,yshift=-0.55cm]similarity_scores.north west)$);

\draw [arrow_dashed] (cosine_similarity_3.east) to  node[midway, xshift=-0.08cm, yshift=-0.55cm,font=\fontsize{25.5}{27.5}\selectfont]  {$S_{L-1}$}  ($([xshift=0cm,yshift=-0.3cm]similarity_scores.west)$);

\draw [arrow_dashed] (cosine_similarity_2.east) to  node[midway, xshift=-0.08cm, yshift=-0.5cm,font=\fontsize{25.5}{27.5}\selectfont]  {$S_L$}  ($([xshift=0cm,yshift=0.55cm]similarity_scores.south west)$);

\draw [arrow_dashed] (dot7_concat) to  node[midway, xshift=-0.08cm, yshift=-0.52cm,font=\fontsize{25.5}{27.5}\selectfont]  {}  ($([xshift=0cm,yshift=0.5cm]similarity_scores.west)$);

\draw [arrow_dashed] (dot8_concat) to  node[midway, xshift=-0.08cm, yshift=-0.52cm,font=\fontsize{25.5}{27.5}\selectfont]  {}  ($([xshift=0cm,yshift=0.9cm]similarity_scores.west)$);

\draw [arrow_dashed] (dot9_concat) to  node[midway, xshift=-0.08cm, yshift=-0.52cm,font=\fontsize{25.5}{27.5}\selectfont]  {}  ($([xshift=0cm,yshift=1.3cm]similarity_scores.west)$);

\draw[arrow_dashed] (similarity_scores)  to node[midway, xshift=-0.05cm, yshift=0.5cm,font=\fontsize{25.5}{27.5}\selectfont] {$\mathbf{S}$}  (layer_selection_loss);

\draw[arrow] (selection_module)  to node[midway, xshift=-0.05cm, yshift=0.5cm,font=\fontsize{25.5}{27.5}\selectfont] {$\mathbf{o}_{a,f}$}  (topk);

\draw[arrow_dashed] (layer_selection_loss.east) -- ++(2.4,0) node[midway, xshift=0.1cm, yshift=0.6cm,font=\fontsize{25.5}{27.5}\selectfont] {${J}^{\mathrm{sel}}$};

\draw [arrow_dashed] (way4) to  node[midway, xshift=-1.45cm, yshift=0.05cm,font=\fontsize{25.5}{27.5}\selectfont]  {}  ++(0,-4.35) -- ++(11.86,0) -- (layer_selection_loss.north);

\draw[arrow] (topk.east)  to node[midway, xshift=-0.05cm, yshift=0.6cm,font=\fontsize{25.5}{27.5}\selectfont] {} ++(1.73,0) -- (l13_topk);

\draw[arrow] ($([xshift=0.3cm]dot12_topk.east)$)  to node[midway, xshift=-0.05cm, yshift=0.6cm,font=\fontsize{25.5}{27.5}\selectfont] {} ++(1.63,0) -- (l13_topk_2);


\draw[arrow] (l13_topk_2)  to node[midway, xshift=1.2cm, yshift=0.55cm,font=\fontsize{25.5}{27.5}\selectfont] {$\mathbf{f}^{\mathrm{sel}}$}  ($([xshift=0cm]l13_topk.east)+(7.8cm,0)$);








\end{tikzpicture}


%% file: sec/3_methods.tex
\section{Method}
\label{sec:method}


\subsection{Preliminaries and Notation}
\label{subsec:notation}

Following Figure \ref{fig:layer_selection_architecture}, let $\mathbf{x}_{v,t} = (\mathbf{x}_{v,t,i}) \in \mathbb{I}^{\raisebox{-0.6ex}{$\scriptstyle C\times H\times W$}}$ denote a normalized multi-view image of $C=3$ color channels, with pixel $\mathbf{x}_{v,t,i} \in \mathbb{I}^{C}$, pixel index $i \in \mathcal{I} = \{1,\dots,H \cdot W\}$, height $H$, width $W$, and $\mathbb{I} = [0,1]$. Here, $v \in \mathcal{V}= \{1,\dots,V\}$ represents one out of $V$ camera view indices, time index $t \in \mathcal{T} = \{1,\dots,T\}$, and total number of frames $T$. A patch embedding layer \cite{dosovitskiy2020image} is applied to $\mathbf{x}_{v,t}$ to produce patch-embedded features $\mathbf{p}_{v,t} =(\mathbf{p}_{v,t,f}) \in \mathbb{R}^{F \times \frac{H}{P} \times \frac{W}{P}}$, with internal hidden dimension index $f \in \mathcal{F}=\{1,\dots,F\}$, internal hidden dimension $F\in \mathbb{N}$, and patch size $P \in \mathbb{N}$, which are passed to the \textit{view-individual} ViT-based image encoder $\mathbf{E}$. The image encoder $\mathbf{E}$ sequentially refines $\mathbf{p}_{v,t}$ through its transformer layers to generate hierarchical image feature representations. We denote an image encoder layer $\mathbf{L}_\ell$ with index $\ell\in\mathcal{L}=\{1,\dots,L\}$, with $L$ being the number of layers. 
As typical in ViT-based multi-view 3D perception methods \cite{liu2023petrv2,bevformerv1}, the encoder output $\mathbf{f}^{\mathrm{sel}}$ is then passed to task-specific feature pyramid networks and decoders for downstream multi-view 3D perception tasks. For better readability, we omit camera view and time indices $(v,t)$ in Sec.\ \ref{subsec:proposed_method} and in encoder $\mathbf{E}$ in Figure \ref{fig:layer_selection_architecture}.




\subsection{Proposed Similarity-Aware\\ \hspace*{-5.3pt}Dynamic Layer Selection \texttt{DLS3D}}
\label{subsec:proposed_method}

In multi-view 3D perception, ViT-based image encoding accounts for most of the computational complexity, as high-resolution image (multi-view) feature tokens are processed by multiple sequential transformer layers \cite{toc3D,nazir2026efficient}. To reduce their computational complexity, existing SOTA methods for efficient multi-view 3D perception \cite{toc3D,nazir2026efficient,sepatch} propose to decrease the number of image feature tokens processed by the transformer layers. While this reduces the per-layer computational complexity, all layers of the image encoder are still executed during inference, limiting the overall achievable efficiency gains. Therefore, we go beyond the token-level reduction paradigm and address efficiency from a complementary direction by exploiting redundancy among the transformer layers of the ViT-based image encoders \cite{sglatrack}. To this end, we propose \texttt{DLS3D}, a similarity-aware dynamic layer selection method for multi-view 3D perception that learns to skip redundant layers in image encoding during inference to reduce the computational complexity of multi-view 3D perception methods.

\begin{figure}[t!]
  \hspace{-3.25em}
  \resizebox{1.15\linewidth}{!}{\input{Figures/layer_selection_loss}}
    \caption{(a)~\textbf{Proposed network architecture of layer selection block}.~(b)~\textbf{Proposed layer selection loss} employed to supervise the layer selection block. Both, (a) and (b), are utilized in Fig.\ \ref{fig:layer_selection_architecture}. }
    \label{fig:layer_select_and_loss}
\end{figure}
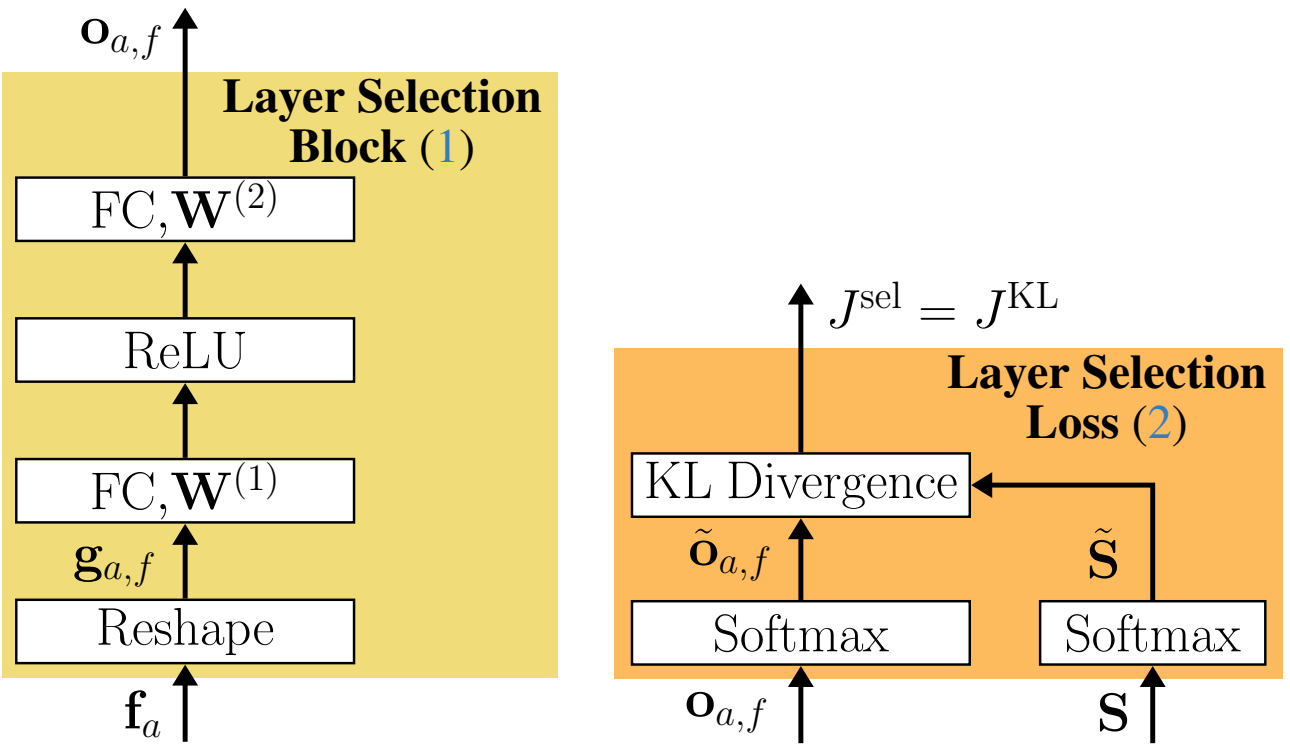

In Figure \ref{fig:layer_selection_architecture}, the detailed network architecture of the proposed \texttt{DLS3D} method for ViT-based image encoder $\mathbf{E}$ in multi-view 3D perception is illustrated. Since early-to-middle layers of $\mathbf{E}$  produce rich and more distinct feature representations, whereas deeper layers exhibit higher representational similarity \cite{sglatrack,AVTrack} (cf.\ Fig.\ \ref{fig:mean_cka_plot}), we define an anchor layer $\mathbf{L}_a$ to separate the early-to-middle layers from the subsequent deeper layers, and execute all layers up to and including $\mathbf{L}_a$ during both training and inference. Here, $a \in \mathcal{L} \setminus \{ \ell=L \} = \{ 1,\dots,L-1\}$ denotes the anchor layer index. As executing all deeper layers after $\mathbf{L}_a$ are regarded as redundant computations, we propose to dynamically select only $K \leq L-a$ representative layers from the deeper layers $\mathcal{L}^{\mathrm{deep}}_a=\{a\!+\!1,\dots,L \}\subset \mathcal{L}$, thereby reducing computational redundancy.

\noindent \textbf{Layer-wise Similarity Scoring}: To learn which $K$ representative layers should be selected, during training, the anchor layer output features representation $\mathbf{f}_a=\mathbf{L}_a(\mathbf{f}_{a-1})\in \mathbb{R}^{F \times \frac{H}{P} \times \frac{W}{P}}$ is propagated through deeper layers $\ell \in \mathcal{L}^{\mathrm{deep}}_a$ to obtain deeper-layer output feature representations $\mathbf{f}_{\ell}=\mathbf{L}_\ell(\mathbf{f}_{\ell-1})\in \mathbb{R}^{F \times \frac{H}{P} \times \frac{W}{P}}$. In parallel, $\mathbf{f}_a$ is passed through each deeper layer $\mathbf{L}_\ell$ individually, producing $\mathbf{f}^{\prime}_{\ell}=\mathbf{L}_\ell(\mathbf{f}_a)\in \mathbb{R}^{F \times \frac{H}{P} \times \frac{W}{P}}$. We then compute the layer-wise cosine similarity scores $\mathbf{S}=(S_\ell)\in\mathbb{R}^{1\times|\mathcal{L}^{\mathrm{deep}}_{a}|}$ between $\mathbf{f}_\ell^{\prime}$, $\ell \in \mathcal{L}^{\mathrm{deep}}_a$, and $\mathbf{f}_L$, using \cite{houben2022inspect}.

The last layer $\mathbf{L}_L$ output feature representation $\mathbf{f}_L$ serves as the training target, as it is typically passed to the downstream task-specific feature pyramid networks in multi-view 3D perception methods \cite{bevformerv1,liu2023petrv2}. Accordingly, maximizing the cosine similarity w.r.t.\ $\mathbf{f}_{L}$ encourages the selected representative layers to preserve feature representations close to $\mathbf{f}_L$. During training, the resulting layer-wise cosine similarity scores $\mathbf{S}$ serve as the supervision signal for the layer selection block, which is described in the following.

\noindent \textbf{Proposed layer selection block}: Fig.\ \ref{fig:layer_select_and_loss} (a) details the proposed layer selection block. The aim of the layer selection block is to dynamically select $K$ representative layers from the deeper layers $\mathbf{L}_\ell$, $\ell \in \mathcal{L}^{\mathrm{deep}}_a$. It receives the anchor layer output features $\mathbf{f}_a$ as input, which are reshaped to compute $\mathbf{g}_a=(\mathbf{g}_{a,f})\in \mathbb{R}^{F \times N}$ with number of feature tokens $N=\frac{H}{P}\cdot\frac{W}{P} \in \mathbb{N}$. Following prior layer selection works \cite{sglatrack,AVTrack}, we employ only the first channel $\mathbf{g}_{a,f}\in\mathbb{R}^{1\times N}$ with internal hidden dimension index $f=1$, which is projected by two fully connected (FC) layers as
\begin{equation}
    \mathbf{o}_{a,f} =
       \mathrm{ReLU} \!\left(
            \mathbf{g}_{a,f}\mathbf{W}^{(1)}
        \right)  \mathbf{W}^{(2)} ,
\label{eq:output}
\end{equation}
to compute selection scores $\mathbf{o}_{a,f} \in \mathbb{R}^{1 \times |\mathcal{L}_{a}^\mathrm{deep}|}$ for all deeper layers, with anchor layer index $a$, learnable FC layer weights $\mathbf{W}^{(1)} \in \mathbb{R}^{N \times N^{\prime}}$, $\mathbf{W}^{(2)} \in \mathbb{R}^{N^{\prime} \times |\mathcal{L}_{a}^\mathrm{deep}|}$, and activation function $\mathrm{ReLU}$. Here, $N^{\prime} = \frac{N}{2} \in \mathbb{N}$ represents the hidden dimension of the layer selection block and $|\mathcal{L}_{a}^\mathrm{deep}|$ denotes the number of deeper layers. \textit{Note that different from prior layer selection works \cite{sglatrack,AVTrack}, we propose to omit the $\mathrm{sigmoid}$ activation function inside the proposed layer selection block and apply the layer selection loss directly on $\mathbf{o}_{a,f}$. This is advantageous since the $\mathrm{sigmoid}$ function performs independent layer-wise gating, resulting in gradient saturation during training}. 

Back to Fig. \ref{fig:layer_selection_architecture}, during inference, the representative layers are dynamically selected from the selection scores $\mathbf{o}_{a,f}$ through a $\mathrm{top}$-$K$ selection operation \cite{sglatrack}, producing selected representative layers 
$\ell =e^{\ast(k)}\in \mathcal{L}_a \subset \mathcal{L}^{\mathrm{deep}}_{a}$, with $e^{\ast(k)}$ being the $k$-th layer index on all $\mathrm{top}$-$K$ list. The selected representative layers are executed in their original order in $\mathcal{L}^{\mathrm{deep}}_a$. For an example with $K=1$, only the single optimal selected deeper layer $\mathbf{L}_{e^{\ast(1)}}$ with $e^{\ast(1)} \in \mathcal{L}_a$ is executed, producing the output feature representation $\mathbf{f}^{\mathrm{sel}}=\mathbf{L}_{e^{\ast(1)}}(\mathbf{f}_a) \in \mathbb{R}^{F \times \frac{H}{P} \times \frac{W}{P}}$, which is passed to task-relevant feature pyramid networks. The layer selection block is supervised by a similarity-aware layer selection loss, which is described in the following.


\begin{table*}[t!]
  \caption{\textbf{Ablation study on layer selection (LS) strategies} for multi-view 3D object detection on $\boldsymbol{\mathcal{D}}^{\mathrm{\textbf{val}}}_{\mathrm{\textbf{NS}}}$ with an \texttt{EVA-02-L} encoder. We compare our \texttt{DLS3D} method with \texttt{Random LS} and two configurations of \texttt{Fixed LS}. Symbol $+$ indicates integration into \texttt{PETRv2} \cite{liu2023petrv2}. }
  \label{ablation_tab:random_fixed_ls}
  \centering
  \setlength{\tabcolsep}{4.0pt}
  \footnotesize
  \begin{tabular}{lrrrrrrrrrrrrr}
    \toprule
    \multirow{2}{*}{\makecell{\textbf{Methods}}}
    & \multirow{2}{*}{\makecell{$a$}} 
    & \multirow{2}{*}{\makecell{\textbf{mAP} \textuparrow \\ (\%) }} 
    & \multirow{2}{*}{\makecell{\textbf{NDS} \textuparrow \\ (\%) }}  
    & \multirow{2}{*}{\textbf{mATE} \textdownarrow} 
    & \multirow{2}{*}{\textbf{mASE} \textdownarrow} 
    & \multirow{2}{*}{\textbf{mAOE} \textdownarrow} 
    & \multirow{2}{*}{\textbf{mAVE} \textdownarrow}  
    & \multirow{2}{*}{\textbf{mAAE} \textdownarrow}
    & \multirow{2}{*}{\makecell{\textbf{$\#$Active} \\ \textbf{params.} \\  \textdownarrow~(M) }}
    & \multirow{2}{*}{\textbf{GFLOPs} \textdownarrow} 
    & \multicolumn{2}{c}{\makecell{\textbf{Latency} \textdownarrow}} 
    & \multirow{2}{*}{\makecell{\textbf{Avg.} \\ \textbf{rank}~\textdownarrow }} \\
      \cmidrule(lr){12-13}
& & & & & & & & & & & $\tau^{\mathrm{E}}$ & $\tau$ &  \\ [1.85pt]
    \midrule
    \texttt{PETRv2} \cite{liu2023petrv2} &  & $\underline{44.5}$ & $\underline{54.2}$ & ${0.663}$ & $\mathbf{0.261}$ & $\mathbf{0.317}$ & $0.388$ & ${0.183}$ & $318.8$ & $3,819$ & $1,\!199$ & $1,\!284$ & $4.09$   \\
    
   
               
   $+$ \texttt{Random LS} & $12$ & $43.1$ & $53.0$ & $0.699$ & $0.263$ & $0.368$ & $\mathbf{0.339}$ & ${0.184}$ & $\mathbf{180.2}$ & $\mathbf{2,\!364}$ & $\mathbf{588}$ & $\mathbf{657}$ & $3.36$  \\

   $+$ \texttt{Fixed LS-1} & & $43.5$ & $53.6$ & $0.685$ & ${0.263}$ & ${0.335}$ & $\underline{0.349}$ & ${0.183}$ & $\mathbf{180.2}$ &  $2,\!459$ &  ${644}$ & ${718}$ & $3.36$  \\

   $+$ \texttt{DLS3D} & $12$ & $43.7$ & $53.7$ & $0.675$ & $\underline{0.262}$ & $0.339$ & ${0.350}$ & ${0.183}$ & $\underline{180.7}$ &  $\underline{2,\!382}$ & $\underline{619}$ & $\underline{693}$ & $\underline{3.09}$  \\ 


       
   $+$ \texttt{Random LS} & $15$ & $\underline{44.5}$ & ${54.1}$ & $\underline{0.660}$ & $\underline{0.262}$ & ${0.335}$ & $0.366$ & $0.186$ & $218.0$ & $2,\!723$ & $750$ & $819$ & $3.45$  \\

    $+$ \texttt{Fixed LS-2}  & & $44.1$ & $54.0$ & ${0.663}$ & $\underline{0.262}$ & $0.336$ & $0.365$ & $\mathbf{0.174}$ & $218.5$ & $2,\!817$ & $770$ & $840$ & $3.91$ \\
    
   $+$ \texttt{DLS3D} & $15$ & $\mathbf{44.7}$ & $\mathbf{54.5}$ & $\mathbf{0.652}$ & $\underline{0.262}$ & $\underline{0.327}$ & $0.363$ & $\underline{0.182}$ & $218.5$ & $2,\!828$ & $763$ & $832$ & $\mathbf{3.00}$ \\

    \bottomrule
  \end{tabular}
\end{table*}

\noindent \textbf{Proposed layer selection loss}:~Fig.\ \ref{fig:layer_select_and_loss} (b) illustrates the proposed layer selection loss employed to supervise the layer selection block by aligning the predicted selection scores $\mathbf{o}_{a,f}$ with layer-wise cosine similarity scores $\mathbf{S}$. Instead of utilizing independent layer-wise gating through $\mathrm{sigmoid}$ \cite{sglatrack,AVTrack}, we propose to formalize the loss over \textit{relative} ranking of the deeper layers.  To this end, both $\mathbf{o}_{a,f}$ and $\mathbf{S}$ are converted to the source and target probability distributions through $\mathrm{softmax}$ as $\tilde{\mathbf{o}}_{a,f} = \mathrm{softmax}(\mathbf{o}_{a,f}) \in \mathbb{I}^{1 \times |\mathcal{L}^{\mathrm{deep}}_{a}|}$ and $\tilde{\mathbf{S}} = (\tilde{S}_{\ell})= \mathrm{softmax}(\mathbf{S}) \in \mathbb{I}^{1 \times |\mathcal{L}^{\mathrm{deep}}_{a}|}$, respectively. The predicted (source) probability distribution $\tilde{\mathbf{o}}_{a,f}=(\tilde{o}_{a,f,\ell})$ is then aligned with the target probability distribution $\mathbf{S}^{\prime}=(\tilde{S}_\ell)$ using Kullback--Leibler (KL) divergence \cite{houben2022inspect}
\begin{equation}
    J^{\mathrm{sel}}  = J^{\mathrm{KL}}   
    =
\sum_{\ell\in\mathcal{\mathcal{L}^{\mathrm{deep}}_\mathrm{a}}} \tilde{S}_{\ell} \log \left( \frac{\tilde{S}_{\ell}} {\tilde{o}_{a,f,\ell}} \right).
\label{eq:kl}
\end{equation}
Note that the loss in (\ref{eq:kl}) is combined with corresponding downstream multi-view 3D perception losses in (\ref{eq:total}).

%% file: Figures/layer_selection_loss.tex



 \definecolor{encoder_decoder}{RGB}{213, 232, 212}
\definecolor{conv}{RGB}{255, 255, 255}
\definecolor{layer_color}{RGB}{252, 153, 161}
\definecolor{cosine_sim_box}{RGB}{253, 211, 177}
\definecolor{cosine_sim}{RGB}{221, 221, 221}
\definecolor{sim_scores}{RGB}{189, 230, 241}
 \definecolor{layer}{RGB}{173, 182, 162}
\definecolor{layer_selection_box}{RGB}{183,192,171}
\definecolor{layer_selection}{RGB}{240, 220, 120}
\definecolor{softmax}{RGB}{253, 187, 93}
\definecolor{block}{RGB}{204, 255, 203}
\definecolor{kl_divergence}{RGB}{229,219,186}
\definecolor{query_color}{RGB}{0, 132, 194}
\definecolor{key_color}{RGB}{199,199, 199}
\definecolor{value_color}{RGB}{0, 132, 194} 
\definecolor{token_compensator}{RGB}{187,219,237}

\tikzstyle{process} = [rectangle,minimum width=5cm, minimum height=1cm, text
centered, draw=black, text=black,line width = 1pt, fill=conv]
 \tikzstyle{arrow} = [-Triangle, line width=2pt]
  \tikzstyle{arrow_wohead} = [line width=2pt]
 \tikzstyle{arrow_dashed} = [-Triangle, dashed, line width=2pt]
 \tikzstyle{label} = [text width= 0.2cm, align=center]
 \tikzstyle{waypoint}=[fill,circle,minimum size=5.5pt,inner sep=0pt]

\tikzstyle{data} = [
    draw, 
    cylinder, 
    line width=1pt, 
    shape border rotate=90,
    cylinder uses custom fill, 
    aspect=0.17,
    cylinder body fill=white,
    cylinder end fill=white,
    minimum height=15pt,
    minimum width=30pt,
    outer sep=0pt, 
    inner sep=4pt,
    align=center
]
\newcommand{\CircularPlus}{
  \tikz[baseline=0.25ex,  scale=0.25]{
    \draw[thick,line width=1] (-0.5,0) -- (0.5,0);  
    \draw[thick,line width=1] (0,-0.5) -- (0,0.5);  
  }
}
 \newcommand{\CircularCross}{
 	\tikz[baseline=0.25ex, line width=1, scale=0.25]{
        	\draw[thick] (-0.5,-0.5) -- (0.5,0.5); 
        	\draw[thick] (-0.5,0.5) -- (0.5,-0.5); 
	}
}

    \newcommand{\CircularOdot}{
  \tikz[baseline=0.25ex, scale=0.25]{
    \draw[line width=0.5] (0,0) circle (1);
    \fill (0,0) circle (0.2);
  }
}



\begin{tikzpicture}[node distance = 1.5cm,font=\fontsize{20}{22}\selectfont]

\coordinate (left_origin) at (0,0);
\coordinate (right_origin) at (9.5,-1.97);

\node (output_project) [ rectangle, minimum width=7.9cm, minimum height=8.6cm,  line width=0pt,draw=none,font=\fontsize{17.5}{19.5}\selectfont,fill=layer_selection] at (left_origin)  {};

\node (ouput_project_label) [minimum width=3.2cm,xshift=-2.5cm,yshift=-0.75cm, minimum height=0.9cm,font=\fontsize{19.5}{21.5}\selectfont] at (output_project.north east)  {\shortstack{\textbf{Layer Selection} \\ \textbf{Block} (\ref{eq:output})}};

\node (flatten) [process,  xshift=-1.35cm,yshift=0.65cm, minimum width=4.8cm, minimum height=0.9cm,inner sep=0,font = \fontsize{21.5}{23.25}\selectfont] at (output_project.south)   {$\mathrm{Reshape}$};

\node (output_project_1) [process, xshift=0cm,yshift=0.5cm, minimum width=4.8cm, minimum height=0.9cm,inner sep=0,font = \fontsize{21.5}{23.25}\selectfont, above of=flatten] {$\mathrm{FC,} \mathbf{W}^{(\mathrm{1})}$};

\node (relu) [process, xshift=0cm,yshift=0.5cm, minimum width=4.8cm, minimum height=0.9cm,inner sep=0,font = \fontsize{21.5}{23.25}\selectfont, above of=output_project_1]   {$\mathrm{ReLU}$};

\node (output_project_2) [process, xshift=0cm,yshift=0.5cm, minimum width=4.8cm, minimum height=0.9cm,inner sep=0,font = \fontsize{21.5}{23.25}\selectfont, above of=relu]   {$\mathrm{FC,} \mathbf{W}^{(\mathrm{2})}$};


\draw[arrow] ($([xshift=0cm]flatten.south)+(0,-1.1cm)$)  to node[midway, xshift=-0.6cm, yshift=-0.15cm,font=\fontsize{22}{24}\selectfont] {$\mathbf{f}_a$}  (flatten.south);

\draw[arrow] (flatten)  to node[midway, xshift=-1.0cm, yshift=-0.08cm,font=\fontsize{22}{24}\selectfont] {$\mathbf{g}_{a,f}$}   (output_project_1);

\draw[arrow] (output_project_1)  to node[midway, xshift=0.19cm, yshift=0.6cm,font=\fontsize{21.5}{23.5}\selectfont] {}  (relu);

\draw[arrow] (relu)  to node[midway, xshift=0.19cm, yshift=0.6cm,font=\fontsize{21.5}{23.5}\selectfont] {}  (output_project_2);



\draw[arrow] (output_project_2.north)  to node[midway, xshift=-0.9cm, yshift=0.75cm,font=\fontsize{22}{24}\selectfont] {$\mathbf{o}_{a,f}$}  ($([xshift=0cm]output_project_2.north)+(0,2.4cm)$);

\node[align=center, anchor=north,yshift=-0.9cm,xshift=0cm, inner sep=-1pt, draw=none,  font=\fontsize{19}{21}\selectfont] 
  at ($(output_project.south) + (0,-0.2)$)
  {\parbox{8cm}{
    (a) \textbf{Proposed layer selection block}.}};

\node (output_project) [ rectangle, minimum width=9.5cm, minimum height=4.7cm,  line width=0pt,draw=none,font=\fontsize{17.5}{19.5}\selectfont,fill=softmax] at (right_origin)  {};

\node (ouput_project_label) [minimum width=3.2cm,xshift=-2.5cm,yshift=-0.75cm, minimum height=0.9cm,font=\fontsize{19.5}{21.5}\selectfont] at (output_project.north east)  {\shortstack{\textbf{Layer Selection} \\ \textbf{Loss} (\ref{eq:kl})}};

\node (log_softmax) [process,  xshift=2.65cm,yshift=0.65cm, minimum width=4.8cm, minimum height=0.9cm,inner sep=0,font=\fontsize{21.5}{23.25}\selectfont] at (output_project.south west)   {$\mathrm{Softmax}$};

\node (softmax) [process,  xshift=3.5cm,yshift=0cm, minimum width=3.2cm, minimum height=0.9cm,inner sep=0, right of=log_softmax,font = \fontsize{21.5}{23.25}\selectfont]    {$\mathrm{Softmax}$};

\node (kl_divergence) [process,  xshift=0cm,yshift=0.6cm, minimum width=4.8cm, minimum height=0.9cm,inner sep=0, above of=log_softmax,font = \fontsize{21.5}{23.25}\selectfont]    {$\mathrm{KL~Divergence}$};

\draw[arrow] ($([xshift=0cm]log_softmax.south)+(0,-1.1cm)$)  to node[midway,xshift=-1.8cm,yshift=-0.11cm, right, font=\fontsize{22}{24}\selectfont] {$\mathbf{o}_{a,f}$}  (log_softmax.south);

\draw[arrow] ($([xshift=0cm]softmax.south)+(0,-1.1cm)$)  to node[midway, right, ,xshift=-0.95cm,yshift=-0.11cm, font=\fontsize{22}{24}\selectfont] {$\mathbf{S}$}  (softmax.south);

\draw[arrow] (softmax)  to node[midway,  xshift=-0.7cm, yshift=-0.15cm,font=\fontsize{22}{24}\selectfont] {$\tilde{\mathbf{S}}$}   ++(0,2.1)  --++(0,0) --   (kl_divergence.east);

\draw[arrow] (log_softmax)  to node[midway, xshift=-1.0cm, yshift=0.06cm,font=\fontsize{22}{24}\selectfont] {$\tilde{\mathbf{o}}_{a,f}$}      (kl_divergence);

\draw[arrow] (kl_divergence.north)  to node[midway,xshift=0.2cm,yshift=0.9cm,right,font=\fontsize{22}{24}\selectfont] {$J^{\mathrm{sel}}=J^{\mathrm{KL}}$}  ($([xshift=0cm]kl_divergence.north)+(0,2.4cm)$);

\node[align=center, anchor=north,yshift=-0.9cm,xshift=0cm, inner sep=-1pt, draw=none,  font=\fontsize{19}{21}\selectfont] 
  at ($(output_project.south) + (0,-0.2)$)
  {\parbox{9.58cm}{
    (b) \textbf{Proposed layer selection loss}.}};

\end{tikzpicture}


%% file: sec/4_experimental_setup.tex
\section{Experimental Setup}
\label{sec:experimental_setup}


\subsection{Datasets}
\label{subsec:datasets}

In Table \ref{table:datasets}, we list the datasets and splits used in our experiments. For multi-view 3D object detection, we conduct our experiments on the well-established NuScenes \cite{caesar2020nuscenes} and Argoverse 2 \cite{Argoverse2} benchmarks, while for multi-view BEV semantic segmentation, following prior work  \cite{liu2023petrv2}, we report results on NuScenes for the \texttt{Driveable area}, \texttt{Lane}, and \texttt{Vehicle} classes. Further dataset details are provided in Supplementary Section~1. Note that the official NuScenes and Argoverse 2 benchmark servers for the test set are unavailable, therefore we follow earlier works \cite{sepatch,toc3D,nazir2026efficient} and report all results on $\mathcal{D}_{\mathrm{NS}}^{\mathrm{val}}$ and $\mathcal{D}_{\mathrm{AV2}}^{\mathrm{val}}$, respectively.

\subsection{Experimental Design, Training, and Metrics}
\label{subsec:experimental_design}

We employ two variants of the widely used \texttt{EVA-02} \cite{fang2024eva} foundation model for multi-view 3D perception, namely \texttt{EVA-02-B} and \texttt{EVA-02-L} as ViT-based image encoders $\mathbf{E}$ to evaluate our proposed method \texttt{DLS3D} vs.\ both token selection methods~\cite{sepatch,toc3D,tgbc,nazir2026efficient} and the layer selection (LS) method \texttt{SGLA} \cite{sglatrack}. Following~\cite{liu2023petrv2,bevformerv1}, we evaluate \texttt{DLS3D} primarily on multi-view 3D object detection, but further demonstrate its generalization to multi-view BEV semantic segmentation. For multi-view 3D object detection, we evaluate \texttt{DLS3D} and the relevant baselines~\cite{sepatch,toc3D,nazir2026efficient} on \texttt{PETRv2}~\cite{liu2023petrv2}, \texttt{StreamPETR}~\cite{streampetr}, and \texttt{OPEN}~\cite{hou2024open}. For multi-view BEV semantic segmentation, we adapt \texttt{ToC3D}~\cite{toc3D} and \texttt{TC}~\cite{nazir2026efficient} with tuned hyperparameters for a fair comparison with \texttt{DLS3D} on \texttt{PETRv2}~\cite{liu2023petrv2}.
    \begin{table}[t!]
      \caption{\textbf{Datasets \& splits} used in our experiments.  }
      \label{table:datasets}
      \centering
      \small
      {
      \setlength{\tabcolsep}{2.5pt} 
      \begin{tabular}{@{}ccrrc@{}}
        \toprule
         \centering Dataset &  Official subsets & \#scenes & \#images & Symbol \\
        \midrule
       \centering \multirow{2}{*}{NuScenes \cite{caesar2020nuscenes} }   & train & $700$ & $168{,}100$ & $\mathcal{D}_{\mathrm{NS}}^{\mathrm{train}}$ \\  [0.4ex]
       \centering    & val & $150$ & $36{,}000$ & $\mathcal{D}_{\mathrm{NS}}^{\mathrm{val}}$ \\ 
         \midrule
    \centering \multirow{2}{*}{Argoverse 2 \cite{Argoverse2}}   & train & $700$ & $770{,}497$ & $\mathcal{D}_{\mathrm{AV2}}^{\mathrm{train}}$ \\  [0.4ex]
      \centering    & val & $150$ & $164{,}829$ & $\mathcal{D}_{\mathrm{AV2}}^{\mathrm{val}}$ \\
      \bottomrule
      \end{tabular}
      }
    \end{table}

\begin{table*}[t!]
  \caption{\textbf{Comparison of \textbf{mAP}, NDS, and various 3D object detection error metrics} on two multi-view 3D object detection methods \texttt{PETRv2} \cite{liu2023petrv2} and \texttt{StreamPETR}~\cite{streampetr}, in dependence on active parameters (M), GFLOPs, and latency (ms), measured \textbf{with a low resolution} of $320\times800$ on $\boldsymbol{\mathcal{D}}^{\mathrm{\textbf{val}}}_{\mathrm{\textbf{NS}}}$ for our proposed method \texttt{DLS3D} vs.\ \texttt{TC} \cite{nazir2026efficient}, \texttt{ToC3D} \cite{toc3D}, and \texttt{SEPatch3D} \cite{sepatch}. Here, \texttt{TS} denotes token selection with token selection ratio $r$ \cite{nazir2026efficient}.~In each table segment, best results bold, second-best underlined.}
  \centering
  \setlength{\tabcolsep}{2.4pt} 

{\footnotesize
\begin{tabular}{cllrrrrrrrrrrrr}
    \toprule
\multirow{2}{*}{\rotatebox{90}{\textbf{Enc.}}} 
& \multirow{2}{*}{\textbf{Methods}} 
& \multirow{2}{*}{\makecell{\textbf{mAP} \textuparrow \\ (\%) }} 
& \multirow{2}{*}{\makecell{\textbf{NDS} \textuparrow \\ (\%) }}  
& \multirow{2}{*}{\textbf{mATE} \textdownarrow} 
& \multirow{2}{*}{\textbf{mASE} \textdownarrow} 
& \multirow{2}{*}{\textbf{mAOE} \textdownarrow} 
& \multirow{2}{*}{\textbf{mAVE} \textdownarrow}  
& \multirow{2}{*}{\textbf{mAAE} \textdownarrow}
& \multirow{2}{*}{\makecell{\textbf{$\#$Active} \\ \textbf{params.} \\  \textdownarrow~(M) }}
& \multirow{2}{*}{\textbf{GFLOPs} \textdownarrow} 
& \multicolumn{2}{c}{\makecell{\textbf{Latency} \textdownarrow}} 
& \multirow{2}{*}{\makecell{\textbf{Avg.} \\ \textbf{rank}~\textdownarrow }} \\
\cmidrule(lr){12-13}
& & & & & & & & & & & $\tau^{\mathrm{E}}$ & $\tau$ & \\[1.9pt]
            \midrule
                 \multirow{3}{*}{\rotatebox{90}{\texttt{RN-50}}} & \texttt{BEVDet} \cite{BEVdet}  & $31.5$ & $39.2$ & $0.703$ & $\underline{0.269}$ & $0.580$ & $\underline{0.864}$ & $\underline{0.243}$ & $\mathbf{48.1}$ &  $\mathbf{1,\!191}$ & $\mathbf{17}$ & $\mathbf{53}$ & $\underline{2.00}$  \\
               
                & \texttt{BEVDepth} \cite{BEVDepth}   & $\underline{34.6}$ & $\underline{40.2}$ & $\underline{0.639}$ & $\mathbf{0.267}$ & $\underline{0.556}$ & $0.984$ & $0.258$  & $\underline{53.6}$ & $\underline{1,\!349}$ & $\underline{37}$ & $\underline{79}$ & ${2.09}$ \\
                
                & \texttt{SOLOFusion} \cite{Solofusion}   & $\mathbf{42.6}$ & $\mathbf{53.6}$ & $\mathbf{0.582}$ & ${0.272}$ & $\mathbf{0.460}$ & $\mathbf{0.261}$ & $\mathbf{0.197}$ & $65.3$ & $1,\!451$ & $40$ & $567$ & $\mathbf{1.91}$  \\
               \midrule

              \multirow{7}{*}{\rotatebox{90}{\texttt{EVA-02-B} \cite{fang2024eva}}} & \texttt{PETRv2} \cite{liu2023petrv2}  &  $39.5$ & $49.2$ & $0.760$ & $0.271$ & $\underline{0.467}$ & $\underline{0.365}$ & $0.190$ & $101.2$ & $1,\!108$ & $375$ & $448$ & $4.09$  \\

               & $+$ \texttt{TS} \cite{nazir2026efficient} ($r=0.5$) &  $38.9$ & $48.9$ & $0.758$ & $0.272$ & $\mathbf{0.466}$ & $0.369$ & $0.191$ & $102.4$  & $814$ & $324$ & $396$ & $4.00$
               \\

               & $+$ \texttt{TS} \cite{nazir2026efficient} ($r=0.3$)  & $37.6$ & $47.9$ & $0.771$ & $0.273$ & $0.474$ & $0.378$ & $0.195$ & $102.4$  & $\underline{684}$ & $296$ & $369$ & $4.55$
               \\

               & $+$ \texttt{TS} \cite{nazir2026efficient} ($r=0.1$) &  $37.4$ & $47.6$ & $0.790$ & $0.274$ & ${0.471}$ & $0.382$ & $\mathbf{0.186}$ & $102.4$  & $\mathbf{623}$ & $\underline{280}$ & $352$ & $4.00$
               \\
                          
              & $+$ \texttt{SEPatch3D} \cite{sepatch} & $36.5$ & $46.0$ & $0.796$ & $0.281$ & $0.549$ & $0.408$ & $0.191$ &  $109.5$ & $1,\!088$ & ${281}$ & $\underline{340}$ & $5.73$ 
              \\
              
              & $+$ \texttt{DLS3D} \hfill ($a=8$)  &  $\underline{39.6}$ & $\underline{49.3}$ & $\underline{0.742}$ & $\underline{0.270}$ & $0.484$ & $0.367$ & $\underline{0.187}$ & $\mathbf{80.4}$ & $906$ & $\mathbf{262}$ & $\mathbf{335}$ & $\mathbf{2.36}$
              \\
              & $+$ \texttt{DLS3D}\hfill ($a=9$) &  $\mathbf{40.2}$ & $\mathbf{49.9}$ & $\mathbf{0.734}$ & $\mathbf{0.266}$ & $0.472$ & $\mathbf{0.355}$ & $0.189$ &  $\underline{87.5}$ & $977$ & $321$ & $394$ & $\underline{2.64}$ \\
        
              \midrule

             \multirow{8}{*}{\rotatebox{90}{\texttt{EVA-02-B} \cite{fang2024eva}}} & \texttt{StreamPETR} \cite{streampetr}  &  $45.9$ & $55.0$ & $0.633$ & $0.271$ & $0.454$ & $0.239$ & $0.198$ & $99.0$ & $561$ & $175$ & $216$ & $5.18$  \\
               
               & $+$ \texttt{TS} \cite{nazir2026efficient} ($r=0.5$) &  $45.7$ & $54.9$ & $0.636$ & $0.272$ & $0.449$ & $\underline{0.238}$ & $0.197$ & $99.6$ & $392$ & $147$ & $187$ & $4.55$
               \\

               & $+$ \texttt{TS} \cite{nazir2026efficient} ($r=0.3$)  &  $45.1$ & $54.2$ & $0.650$ & $0.272$ & $0.467$ & $0.241$ & $0.199$ & $99.6$ & $\underline{338}$ & $134$ & $173$ & $5.00$
               \\

               & $+$ \texttt{TS} \cite{nazir2026efficient} ($r=0.1$) &  $44.9$ & $53.9$ & $0.659$ & $0.272$ & $0.479$ & $0.243$ & $0.201$ & $99.6$ & $\mathbf{311}$ & $\underline{128}$ & $\underline{166}$ & $5.27$
               \\
           
              & $+$ \texttt{ToC3D} \cite{sepatch} & $46.1$ & $55.9$ & $\mathbf{0.619}$ & $\underline{0.268}$ & $0.389$ & $0.248$ & $0.196$ & $104.2$ & $501$ & $149$ & $188$ & $4.27$ 
              \\
               & $+$ \texttt{SEPatch3D} \cite{sepatch} & $44.7$ & $54.4$ & $0.656$ & $0.269$ & $0.426$ & $0.255$ & $\mathbf{0.191}$ & $107.3$ & $550$ & $136$ & $171$ & $5.18$ 
              \\
              
              & $+$ \texttt{DLS3D}\hfill ($a=8$) &  $\underline{46.6}$ & $\underline{56.3}$ & $0.625$ & $\mathbf{0.266}$ & $\mathbf{0.372}$  & $0.240$ & $0.196$ & $\mathbf{63.8}$ & $460$ & $\mathbf{124}$ & $\mathbf{163}$ & $\mathbf{2.09}$
              \\
    
              & $+$ \texttt{DLS3D}\hfill ($a=9$) &  $\mathbf{47.0}$ & $\mathbf{56.6}$ & $\underline{0.622}$ & $\mathbf{0.266}$ & $\underline{0.374}$ & $\mathbf{0.236}$ & $\underline{0.193}$ & $\underline{70.9}$ & $496$ & $142$ & $183$ & $\underline{2.45}$ \\
            \midrule
              \multirow{7}{*}{\rotatebox{90}{\texttt{EVA-02-L} \cite{fang2024eva}}} & \texttt{PETRv2} \cite{liu2023petrv2}  &  $\underline{44.5}$ & $\underline{54.2}$ & ${0.663}$ & $\mathbf{0.261}$ & $\mathbf{0.317}$ & $0.388$ & $\underline{0.183}$ & $318.8$ & $3,\!819$ & $1,\!199$ & $1,\!284$ & $3.64$  \\
               
               & $+$ \texttt{TS} \cite{nazir2026efficient} ($r=0.5$)  & ${44.4}$ & ${54.1}$ & $\underline{0.660}$ & $\mathbf{0.261}$ & $\underline{0.321}$ & ${0.387}$ & $\mathbf{0.182}$ & $320.4$ & $2,\!790$ & $1,\!022$ & $1,\!095$ & $3.27$
               \\

               & $+$ \texttt{TS} \cite{nazir2026efficient} ($r=0.3$)   & $43.4$ & $53.3$ & ${0.683}$ & $\underline{0.262}$ & $0.323$ & ${0.391}$ & ${0.184}$ & $320.4$ & $\underline{2,\!308}$  & $924$ & $998$ & $3.91$
               \\

               & $+$ \texttt{TS} \cite{nazir2026efficient} ($r=0.1$) & $42.1$ & $52.1$ & $0.701$ & ${0.265}$ & $0.336$ & $0.399$ & ${0.190}$ & $320.4$ &  $\mathbf{2,\!091}$  & ${877}$ & ${942}$ & $4.73$
               \\
                          
               & $+$ \texttt{SEPatch3D} \cite{sepatch} & $42.8$ & $53.0$ & $0.683$ & $\underline{0.262}$ & $0.335$ & $0.380$ & $0.185$ & $331.3$ & $3,\!097$ & $996$ & $1057$ & $4.73$
              \\
              
              & $+$ \texttt{DLS3D}\hfill ($a=12$) & $43.7$ & $53.7$ & $0.675$ & $\underline{0.262}$ & $0.339$ & $\mathbf{0.350}$ & $\underline{0.183}$ & $\mathbf{180.7}$ & ${2,\!382}$ & $\mathbf{619}$ & $\mathbf{693}$ & $\underline{2.73}$
              \\
    
              & $+$ \texttt{DLS3D}\hfill ($a=15$) & $\mathbf{44.7}$ & $\mathbf{54.5}$ & $\mathbf{0.652}$ & $\underline{0.262}$ & $0.327$ & $\underline{0.363}$ & $\mathbf{0.182}$ & $\underline{218.5}$ & $2,\!828$ & $\underline{763}$ & $\underline{832}$ & $\mathbf{2.09}$
               \\

             \midrule
        \bottomrule
     \end{tabular}
     }
    \label{table:low_res_quantitative_results}
\end{table*}

To further assess the contribution of the proposed similarity-guided learned layer selection, we create two additional LS baselines: (1) \texttt{Random LS} and (2) \texttt{Fixed LS}. In \texttt{Random LS}, $K$ representative layers are selected randomly during inference. In contrast, \texttt{Fixed LS} employs a fixed set of layers as these layers retain the highest amount of information (cf.\ Fig.\ \ref{fig:mean_cka_plot}). We consider two configurations of \texttt{Fixed LS} to match the two \texttt{DLS3D} settings with different anchor layer indices $a$.~Specifically, \texttt{Fixed LS-1} employs the layer set $\mathcal{L}^{\mathrm{fixed1}}\!=\!\{1,2,3,4,5,6,8,9,10,12,13,14,15\}\subset\mathcal{L}$, while \texttt{Fixed~LS-2} further extends $\mathcal{L}^{\mathrm{fixed1}}$ as $\mathcal{L}^{\mathrm{fixed2}}\!=\!\mathcal{L}^{\mathrm{fixed1}}\cup\{18,19,21\}$. To ensure a fair comparison with \texttt{DLS3D}, both \texttt{Random LS} and the two configurations of \texttt{Fixed LS} are evaluated with fine-tuning. For \texttt{DLS3D}, we employ anchor layer indices $a\in\{8,9\}$ for \texttt{EVA-02-B} and $a\in\{12,15\}$ for \texttt{EVA-02-L}, with $K\!=\!1$ representative layers for maximum efficiency~\cite{sglatrack}. We also provide results with $K\!>\!1$ in Supplementary Section 2. Further, we reproduced all baselines using their respective open-source implementations and adapted them to settings not covered by them, including multi-view BEV semantic segmentation. All models are trained on an \texttt{NVIDIA-H100} GPU and evaluated on a workstation-class \texttt{NVIDIA-GV100} GPU to simulate a realistic deployment setting. Across all experiments, we set the number of camera views to $V=6$ for NuScenes~\cite{caesar2020nuscenes} and $V=7$ for Argoverse 2~\cite{Argoverse2}. Further, both \texttt{EVA-02-B} and \texttt{EVA-02-L} contain $L=12$ and $L=24$ layers, respectively.~Additional implementation details are provided in Supplementary Section~4. 

Following prior works~\cite{sglatrack,AVTrack}, the proposed selection loss $J^{\mathrm{KL}}$ (\ref{eq:kl}) is incorporated as an auxiliary loss into the multi-view 3D perception objective $J^{\mathrm{3D}}$ providing
\begin{equation}
J^{\mathrm{total}} = J^{\mathrm{3D}} + \lambda J^{\mathrm{KL}}, 
\label{eq:total}
\end{equation}
where $\lambda=5$ controls the contribution of $J^{\mathrm{KL}}$ in $J^{\mathrm{total}}$.





\begin{table*}[t!]
  \caption{\textbf{Comparison of mAP, NDS, and various 3D object detection error metrics} on three multi-view 3D object detection methods \texttt{PETRv2} \cite{liu2023petrv2}, \texttt{StreamPETR}~\cite{streampetr}, and \texttt{OPEN} \cite{hou2024open}, in dependence on active parameters (M), GFLOPs, and latency (ms), measured \textbf{with two high resolutions} of $640\times1600$ and $800\times1600$ on $\boldsymbol{\mathcal{D}}^{\mathrm{\textbf{val}}}_{\mathrm{\textbf{NS}}}$ with an \texttt{EVA-02-L} \cite{fang2024eva} image encoder for our \texttt{DLS3D} vs.\ various baselines. }
  \centering
  \setlength{\tabcolsep}{2.4pt} 

{\footnotesize
\begin{tabular}{lrrrrrrrrrrrrr}
    \toprule 
\multirow{2}{*}{\textbf{Methods}} 
& \multirow{2}{*}{\makecell{\textbf{Image} \\ \textbf{Resolution}}}
& \multirow{2}{*}{\makecell{\textbf{mAP} \textuparrow \\ (\%) }} 
& \multirow{2}{*}{\makecell{\textbf{NDS} \textuparrow \\ (\%) }}  
& \multirow{2}{*}{\textbf{mATE} \textdownarrow} 
& \multirow{2}{*}{\textbf{mASE} \textdownarrow} 
& \multirow{2}{*}{\textbf{mAOE} \textdownarrow} 
& \multirow{2}{*}{\textbf{mAVE} \textdownarrow}  
& \multirow{2}{*}{\textbf{mAAE} \textdownarrow}
& \multirow{2}{*}{\makecell{\textbf{$\#$Active} \\ \textbf{params.} \\  \textdownarrow~(M) }}
& \multirow{2}{*}{\textbf{GFLOPs} \textdownarrow} 
& \multicolumn{2}{c}{\makecell{\textbf{Latency} \textdownarrow}} 
& \multirow{2}{*}{\makecell{\textbf{Avg.} \\ \textbf{rank}~\textdownarrow }} \\
\cmidrule(lr){12-13}
 & & & & & & & & & & & $\tau^{\mathrm{E}}$ & $\tau$ & \\[1.8pt] 
            \midrule
 
               \texttt{PETRv2} \cite{liu2023petrv2}  & $640\times1600$ & $\underline{48.4}$ & $\underline{56.8}$ & $\underline{0.678}$ & $\underline{0.260}$ & $\underline{0.268}$ & $0.340$ & $0.194$ & $318.8$ & $14,\!864$ & $4,\!036$ & $4,\!354$ & $3.45$  \\
               
               $+$ \texttt{TS} \cite{nazir2026efficient} ($r=0.5$) & $640\times1600$ &  $48.1$ & $56.6$ & $0.680$ & $\underline{0.260}$ & $0.271$ & $0.339$ & $0.194$ & $322.0$  & $10,\!594$ & $3,\!269$ & $3,\!586$ & $3.55$
               \\

               $+$ \texttt{TS} \cite{nazir2026efficient} ($r=0.3$)  & $640\times1600$ &  $46.8$ & $55.8$ & $0.691$ & $\underline{0.260}$ & $0.269$ & $0.344$ & $0.196$ & $322.0$ & $\underline{8,\!580}$ & $2,\!848$ & $3,\!166$ & $3.82$
               \\

               $+$ \texttt{TS} \cite{nazir2026efficient} ($r=0.1$) & $640\times1600$ &  $43.3$ & $53.5$ & $0.738$ & $\underline{0.260}$ & $0.276$ & $0.348$ & $0.197$ & $322.0$ & $\mathbf{7,\!565}$ & $\underline{2,\!627}$ & $\underline{2,\!945}$ & $4.00$
               \\
                          
              
               $+$ \texttt{DLS3D} \hfill ($a=12$)  & $640\times1600$ &  $47.7$ & $56.4$ & $\underline{0.678}$ & $\underline{0.260}$ & $0.290$ & $\mathbf{0.324}$ & $\mathbf{0.189}$ & $\mathbf{164.0}$ & $9,\!756$ & $\mathbf{2,\!193}$ & $\mathbf{2,\!510}$ & $\underline{2.36}$
              \\
    
               $+$ \texttt{DLS3D} \hfill ($a=15$)  & $640\times1600$ &  $\mathbf{49.4}$ & $\mathbf{57.7}$ & $\mathbf{0.648}$ & $\mathbf{0.259}$ & $\mathbf{0.261}$ & $\underline{0.334}$ & $\underline{0.191}$ & $\underline{226.0}$ & $11,\!134$ & $2,\!682$ & $3,\!001$ & $\mathbf{2.00}$ \\
        
              \midrule

              \texttt{StreamPETR} \cite{streampetr}  & $800\times1600$ &   $\underline{55.5}$ & $\underline{63.0}$ & ${0.539}$ & ${0.255}$ & $0.258$ & $0.231$ & $0.199$ & ${316.6}$ & $9,\!457$ & $2,\!571$ & $2,\!724$ & $4.73$   \\
               
              $+$ \texttt{TS} \cite{nazir2026efficient} ($r=0.5$)  & $800\times1600$ & $\underline{55.5}$ & $\underline{63.0}$ & ${0.539}$ & ${0.255}$ & $0.256$ & ${0.230}$ & ${0.196}$ & ${318.2}$ & $6,\!416$ & $1,\!954$ & $2,\!098$ & $3.64$  \\

               $+$ \texttt{TS} \cite{nazir2026efficient} ($r=0.3$)  & $800\times1600$ & $\underline{55.5}$ & $\underline{63.0}$ & $0.541$ & $\underline{0.254}$ & $0.258$ & $0.231$ & $0.197$ & ${318.2}$  & $\underline{5,\!471}$ & ${1,\!737}$ & ${1,\!880}$ & $3.36$  \\   

               $+$  \texttt{TS} \cite{nazir2026efficient} ($r=0.1$)  & $800\times1600$ & $54.1$ & ${62.1}$ & $0.556$ & $\underline{0.254}$ & ${0.254}$ & $0.234$ & $\mathbf{0.194}$ & ${318.2}$ & $\mathbf{5,\!035}$ & $\underline{1,\!652}$ & $\underline{1,\!789}$ & $3.18$ \\ 
              
               $+$ \texttt{ToC3D} \cite{toc3D} & $800\times1600$ & ${55.2}$ & $\underline{63.0}$ & $\underline{0.534}$ & $0.257$ & $\mathbf{0.241}$ & $0.231$ & $0.200$ & $324.4$ & $7,\!503$ & $2,\!020$ & $2,\!171$ & $4.45$  \\
               
               $+$ \texttt{SEPatch3D} \cite{sepatch} & $800\times1600$ & $52.5$ & $60.5$ & $0.584$ & $0.258$ & $0.302$ & $0.242$ & $\underline{0.195}$ & $329.1$ & $7,\!249$ & $1,\!794$ & $1,\!909$ & $5.36$ 
              \\
               $+$ \texttt{DLS3D} \hfill ($a=12$) & $800\times1600$ &  $54.6$ & $62.3$ & $0.555$ & $0.257$ & $0.258$  & $\underline{0.227}$ & $0.198$ & $\mathbf{190.6}$ & $6,\!021$ & $\mathbf{1,\!369}$ & $\mathbf{1,\!522}$ & $\underline{3.09}$
              \\
    
              $+$ \texttt{DLS3D} \hfill ($a=15$) & $800\times1600$ &  $\mathbf{55.7}$ & $\mathbf{63.4}$ & $\mathbf{0.524}$ & $\mathbf{0.252}$ & $\underline{0.248}$ & $\mathbf{0.223}$ & $0.197$ & $\underline{228.3}$ & $6,\!905$ & $1,\!719$ & $1,\!871$ & $\mathbf{2.18}$ \\
            \midrule
              \texttt{OPEN} \cite{hou2024open}  & $800\times1600$ &  ${57.3}$ & ${64.4}$ & ${0.511}$ & $\underline{0.254}$ & ${0.265}$ & $0.192$ & ${0.201}$ & $324.5$ & $9,\!714$ & $2,\!634$ & $2,\!830$ & $4.36$  \\
               
              $+$ \texttt{TS} \cite{nazir2026efficient} ($r=0.5$)  & $800\times1600$ & $55.9$ & $63.5$ & $0.529$ & $\underline{0.254}$ & $0.265$ & $0.195$ & $0.199$ & $327.8$ & $7,\!543$ & $2,\!152$ & $2,\!344$ & $4.73$
               \\

               $+$ \texttt{TS} \cite{nazir2026efficient} ($r=0.3$)   & $800\times1600$ & $55.7$ & $63.1$ & $0.532$ & $\underline{0.254}$ & $\underline{0.262}$ & $0.194$ & $0.198$ & $327.8$ & $6,\!827$ & $2,\!011$ & $2,\!200$ & $4.27$  
               \\

               $+$ \texttt{TS} \cite{nazir2026efficient} ($r=0.1$) & $800\times1600$ & $55.8$ & $63.5$ & $0.527$ & $\underline{0.254}$ & $0.267$ & $0.196$ & $\underline{0.197}$ & $327.8$ & $\underline{6,\!236}$ & $1,\!964$ & $2,\!165$ & $4.00$
               \\
                          
               $+$ \texttt{SEPatch3D} \cite{sepatch} & $800\times1600$ & $\underline{57.5}$ & $\underline{64.9}$ & $\underline{0.490}$ & $\mathbf{0.252}$ & $0.264$ & $\underline{0.190}$ & $\underline{0.197}$ & $337.1$ & $7,\!457$ & $1,\!752$ & $1,\!902$ & $2.73$
              \\
              
              $+$ \texttt{DLS3D} \hfill ($a=12$) & $800\times1600$ & $57.2$ & $64.7$ & $\underline{0.490}$ & $\mathbf{0.252}$ & $0.264$ & $\underline{0.190}$ & $\underline{0.197}$ & $\mathbf{198.5}$ & $\mathbf{6,\!227}$ & $\mathbf{1,\!354}$ & $\mathbf{1,\!549}$ & $\underline{1.91}$
              \\
    
              $+$ \texttt{DLS3D} \hfill ($a=15$) & $800\times1600$ & $\mathbf{58.3}$ & $\mathbf{65.4}$ & $\mathbf{0.481}$ & ${0.255}$ & $\mathbf{0.260}$ & $\mathbf{0.186}$ & $\mathbf{0.196}$ & $\underline{236.3}$ & ${7,\!112}$ & $\underline{1,\!674}$ & $\underline{1,\!870}$ & $\mathbf{1.73}$
               \\

             \midrule
        \bottomrule
     \end{tabular}
     }
    \label{table:high_res_quantitative_results}
\end{table*}

To evaluate multi-view 3D object detection and BEV semantic segmentation results, we employ the standard metrics used in the respective benchmarks.~For NuScenes 3D object detection \cite{caesar2020nuscenes}, we report mean average precision (mAP), NuScenes detection score (NDS), and the true positive error metrics, including mean average translation error (mATE), mean average scale error (mASE), mean average orientation error (mAOE), mean average velocity error (mAVE), and mean average attribute error (mAAE). For Argoverse 2~\cite{Argoverse2} 3D object detection, we report the mAP and composite detection score (CDS). For multi-view BEV semantic segmentation, we report the intersection over union (IoU) for each evaluated class and the mean IoU (mIoU) over all classes. To measure the efficiency of each method, we report the number of active parameters, giga floating point operations (GFLOPs), image encoder $\mathbf{E}$ inference latency $\tau^{\mathrm{E}}$, and total latency $\tau$ \cite{toc3D,sepatch,nazir2026efficient}, where $\tau^{\mathrm{E}}$ and $\tau$ denote the wall-clock times for image encoding and end-to-end inference, respectively. Here, the number of active parameters in millions (M) denotes the number of model parameters activated in a single inference pass. Further, to summarize performance and efficiency, we report the average (avg.) rank~\cite{Urgent1,Urgent2} across all metrics within each table segment for both multi-view 3D perception tasks.

%% file: sec/5_results.tex
\section{Experimental Results and Discussion}
\label{sec:experimental_results_and_discussion}

\subsection{Ablation Studies}
\label{subsec:ablation_studies}

In Table \ref{ablation_tab:random_fixed_ls}, we present an ablation study on the layer selection (LS) strategy for the multi-view 3D object detection at an input resolution of $320\times800$ on $\mathcal{D}^{\mathrm{val}}_{\mathrm{NS}}$ with two anchor layer selection indices $a=12$ and $a=15$ using an \texttt{EVA-02-L} \cite{fang2024eva} encoder. We compare our similarity-guided \texttt{DLS3D} method with \texttt{Random LS} and two configurations of \texttt{Fixed LS}, all integrated into \texttt{PETRv2} \cite{liu2023petrv2}. As shown in Table \ref{ablation_tab:random_fixed_ls}, interestingly, both \texttt{Random LS} with $a=12$ and \texttt{Fixed LS-1} reach exactly the same avg.\ rank of $3.36$. However, \texttt{Fixed-LS-2} falls behind \texttt{Random LS} for $a=15$,  with a worse avg.\ rank of $3.91$ vs.\ $3.45$. \textit{For both $a=12$ and $a=15$, our similarity-guided \texttt{DLS3D} method achieves the second best and best overall avg.\ ranks of $3.09$ and $3.00$, respectively, indicating that learning to select layers based on the similarity of layer output features gives the best efficiency vs.\ performance trade-off.} Accordingly, we employ our similarity-guided \texttt{DLS3D} with fine-tuning for all the reported results in paper.

In Table \ref{ablation_tab:layer_selection_loss}, we present an ablation study on the layer selection loss for \texttt{DLS3D} at an input resolution of $320\times800$ on $\mathcal{D}^{\mathrm{val}}_{\mathrm{NS}}$ with an anchor layer selection index $a\!=\!10$ and an \texttt{EVA-02-L} \cite{fang2024eva} encoder integrated into \texttt{PETRv2} \cite{liu2023petrv2}. For this ablation, we set the anchor layer index $a\!=\!10$ to skip a large number of deeper layers, making the configuration more sensitive to the quality of the layer selection loss. We compare our proposed layer selection loss (\ref{eq:kl}) shown in Fig.\ \ref{fig:layer_select_and_loss}(b) vs.\ the widely used layer selection loss by \texttt{SGLA} \cite{sglatrack}, while employing the same layer selection block ( Fig.\ \ref{fig:layer_select_and_loss}(a)) for both losses. The \texttt{SGLA} loss applies independent layer-wise gating to the predicted selection scores $\mathbf{o}_{a,f}$ (\ref{eq:output}) using a $\mathrm{sigmoid}$ activation, whereas the proposed layer selection loss models the \textit{relative} ranking of the deeper layers through $\mathrm{softmax}$, resulting in smoother gradient flow during training. As shown in Table \ref{ablation_tab:layer_selection_loss}, the proposed layer selection loss  improves four out of seven metrics, with three being on-par. \textit{These results indicate that modeling the relative ranking of deeper layers provides a more effective supervision signal than independent layer-wise gating for the multi-view 3D object detection}.~Accordingly, we use the proposed layer selection loss (\ref{eq:kl}) in \texttt{DLS3D} for all the reported results.
\begin{table}[t!]
  \caption{\textbf{Ablation study on the layer selection loss} for \texttt{DLS3D} on $\boldsymbol{\mathcal{D}}^{\mathrm{\textbf{val}}}_{\mathrm{\textbf{NS}}}$ with an anchor layer index $a=10$ using an \texttt{EVA-02-L} \cite{fang2024eva} encoder. We compare the proposed layer selection loss (\ref{eq:kl}) (Fig.\ \ref{fig:layer_select_and_loss}(b)) vs.\ the layer selection loss by \texttt{SGLA} \cite{sglatrack}, both integrated into \texttt{PETRv2} \cite{liu2023petrv2}. Best results bold. }
  \label{ablation_tab:layer_selection_loss}
  \centering
  \setlength{\tabcolsep}{1.3pt}
  \footnotesize
  \begin{tabular}{lr@{\hspace{4pt}}rrrrrr}
    \toprule
      \makecell{\textbf{Layer} \\\textbf{Selection}\\\textbf{Loss}}
      & \makecell{\textbf{mAP}\\$\uparrow$~(\%)}
      & \makecell{\textbf{NDS}\\$\uparrow$~(\%)}
      & \makecell{\textbf{mATE}~$\downarrow$}
      & \makecell{\textbf{mASE}~$\downarrow$}
      & \makecell{\textbf{mAOE}~$\downarrow$}
      & \makecell{\textbf{mAVE}~$\downarrow$}
      & \makecell{\textbf{mAAE}~$\downarrow$} \\
    \midrule
    \texttt{SGLA}~\cite{sglatrack}
      & $40.8$ & $51.0$ & $\mathbf{0.71}$ & $0.27$ & $0.42$ & $\mathbf{0.34}$ & $\mathbf{0.19}$ \\
    (\ref{eq:kl})
      & $\mathbf{41.6}$ & $\mathbf{51.9}$ & $\mathbf{0.71}$ & $\mathbf{0.26}$ & $\mathbf{0.39}$ & $\mathbf{0.34}$ & $\mathbf{0.19}$ \\
    \bottomrule
  \end{tabular}
\end{table}

\begin{table*}[t!]
  \caption{\textbf{Comparison of per-class IoU and mIoU for multi-view BEV semantic segmentation} on \texttt{PETRv2} \cite{liu2023petrv2}, in dependence on active parameters (M), GFLOPs, and latency, measured \textbf{with a high resolution} of $928\times1600$ on $\boldsymbol{\mathcal{D}}^{\mathrm{\textbf{val}}}_{\mathrm{\textbf{NS}}}$ with an \texttt{EVA-02-L} \cite{fang2024eva} image encoder for our method \texttt{DLS3D} vs.\ \texttt{TC} \cite{nazir2026efficient}, and \texttt{ToC3D} \cite{toc3D}. Here, \texttt{Drive}, \texttt{Lane}, and \texttt{Vehicle} represent different groups of classes.}
  \label{table:sem_seg_high_resolution}
  \centering
  \setlength{\tabcolsep}{2.0pt}
{\footnotesize
\begin{tabular}{lrrrrrrrrrr}
    \toprule 
 \multirow{2}{*}{\textbf{Methods}}  
& \multicolumn{3}{c}{\textbf{IoU} \textuparrow~(\%)}
& \multirow{2}{*}{\makecell{\textbf{mIoU} \textuparrow \\ (\%)}}
& \multirow{2}{*}{\makecell{\textbf{$\#$Active} \\ \textbf{params.} \\  \textdownarrow~(M) }}
& \multirow{2}{*}{\textbf{GFLOPs} \textdownarrow} 
& \multicolumn{2}{c}{\makecell{\textbf{Latency} \textdownarrow}} 
& \multirow{2}{*}{\makecell{\textbf{Avg.} \\ \textbf{rank}~\textdownarrow }} \\
\cmidrule(lr){2-4} \cmidrule(lr){8-9}
 & \textbf{\texttt{Drive}} & \textbf{\texttt{Lane}} & \textbf{\texttt{Vehicle}} & & & & $\tau^{\mathrm{E}}$ & $\tau$  \\ [1.8pt]
    \midrule
     \texttt{PETRv2} \cite{liu2023petrv2}  & $\mathbf{87.1}$ & $\mathbf{52.1}$ & $\mathbf{47.9}$ & $\mathbf{62.4}$ & $318.5$ & $34{,}180$ & $5{,}720$ & $6{,}174$ & $3.50$ \\
    $+$ \texttt{ToC3D} \cite{toc3D}  & ${86.3}$ & ${50.9}$ & ${47.2}$ & ${61.5}$ & $326.2$ & $26{,}285$ & $4{,}261$ & $4{,}710$ & $4.50$ \\
    $+$ \texttt{TS} \cite{nazir2026efficient} ($r=0.5$)  & $\underline{87.0}$ & $\underline{52.0}$ & $\underline{47.8}$ & $\underline{62.3}$ & $320.1$ & $22{,}434$ & $4{,}660$ & $5{,}099$ & $\underline{3.25}$ \\
    $+$ \texttt{TS} \cite{nazir2026efficient} ($r=0.3$)  & ${86.7}$ & ${51.5}$ & ${46.6}$ & ${61.6}$ & $320.1$ & $\underline{15{,}827}$ & $4{,}017$ & $4{,}467$ & $3.63$ \\
    $+$ \texttt{TS} \cite{nazir2026efficient} ($r=0.1$)  & ${86.1}$ & ${50.4}$ & ${46.9}$ & ${61.1}$ & $320.1$ & $\mathbf{10{,}520}$ & $\underline{3{,}370}$ & $\underline{3{,}809}$ & ${3.50}$ \\
    $+$ \texttt{DLS3D} \hfill ($a=12$) & ${86.7}$ & ${51.2}$ & ${46.6}$ & ${61.5}$ & $\mathbf{196.8}$ & $19{,}443$ & $\mathbf{2{,}680}$ & $\mathbf{3{,}087}$ & $\mathbf{3.00}$ \\
    $+$ \texttt{DLS3D} \hfill ($a=15$) & $\underline{87.0}$ & ${51.9}$ & ${47.5}$ & ${62.1}$ & $\underline{234.6}$ & $23{,}451$ & ${3{,}575}$ & ${3{,}859}$ & $\mathbf{3.00}$ \\
    \bottomrule
\end{tabular}
}
\end{table*}




\subsection{Comparison to State of the Art}
\label{subsec:sota_comparison}

\subsubsection{Multi-View 3D Object Detection}
\label{subsubsec:3d_object_detection_results}

In Table \ref{table:low_res_quantitative_results}, we show a detailed comparison of mAP, NDS, and the 3D object detection error metrics on \textit{two} multi-view 3D object detection methods \texttt{PETRv2} \cite{liu2023petrv2} and \texttt{StreamPETR} \cite{streampetr}, in dependence on active parameters, GFLOPs, and latencies, measured with a \textit{low} resolution of $320\!\times\!800$ on $\mathcal{D}^{\mathrm{val}}_{\mathrm{NS}}$ for our proposed method \texttt{DLS3D} vs.\ \texttt{TC} \cite{nazir2026efficient}, \texttt{ToC3D} \cite{toc3D}, and \texttt{SEPatch3D} \cite{sepatch}. This low-resolution setting represents a practical configuration with \texttt{EVA-02-B} and \texttt{EVA-02-L} image encoders, while maintaining a favorable trade-off between efficiency vs.\ performance for deployment. Our proposed method and the baselines \texttt{TC}, \texttt{ToC3D}, and \texttt{SEPatch3D} are integrated into \texttt{PETRv2}\cite{liu2023petrv2} and \texttt{StreamPETR} \cite{streampetr}. We report and rank results separately in table segments depending on multi-view 3D object detection methods and encoders. For a fair comparison, we also include as first table segment some important dense BEV methods such as \texttt{BEVDet} \cite{BEVdet}, \texttt{BEVDepth} \cite{BEVDepth}, and \texttt{SOLOFusion} \cite{Solofusion}. All dense BEV methods employ the \texttt{ResNet-50 (RN-50)} \cite{resnet50} image encoder \cite{BEVdet,BEVDepth,Solofusion}. Overall, we observe that our \texttt{DLS3D} configurations achieve the two strongest avg.\ ranks in all ViT-based table segments. For \texttt{EVA-02-B}, across \texttt{PETRv2} and \texttt{StreamPETR}, \texttt{DLS3D} with $a\in\{8,9\}$ outperforms the SOTA method \texttt{SEPatch3D} in most metrics, while maintaining comparable total latency. For \texttt{EVA-02-L}, \texttt{DLS3D} with $a=15$ improves mAP by $1.9\%$ absolute ($42.8\%$ vs.\ $44.7\%$) and NDS by $1.5\%$ absolute ($53.0\%$ vs.\ $54.5\%$), while reducing the active parameters by $34\%$ ($218.5$\,M vs.\ $331.3$\,M), GFLOPs by $9\%$ ($2{,}828$ vs.\ $3{,}097$), and total latency by $21\%$ ($832$\,ms vs.\ $1{,}057$\,ms). Additional results on $\mathcal{D}^{\mathrm{AV2}}_{\mathrm{val}}$ and qualitative comparisons are provided in Supplementary Sections~3 and~5, respectively.

In Table \ref{table:high_res_quantitative_results}, we provide a comprehensive comparison of
mAP, NDS, and various 3D object detection error metrics on \textit{three} multi-view 3D object detection methods \texttt{PETRv2} \cite{liu2023petrv2}, \texttt{StreamPETR} \cite{streampetr}, and \texttt{OPEN} \cite{hou2024open} in dependence on active parameters, GFLOPs, and latencies, measured with two \textit{high} resolutions of $640\!\times\!1600$ and $800\!\times\!1600$ on $\mathcal{D}^{\mathrm{val}}_{\mathrm{NS}}$ for our proposed method \texttt{DLS3D} vs.\ \texttt{TC} \cite{nazir2026efficient}, \texttt{ToC3D} \cite{toc3D}, and \texttt{SEPatch3D} \cite{sepatch}. This high-resolution setting with \texttt{EVA-02-L} provides a more performance-oriented evaluation, where the increased image resolution improves the detection performance, but at an expense of higher GFLOPs and latency. Similar to Table \ref{table:low_res_quantitative_results}, we observe that both \texttt{DLS3D} configurations achieve the two strongest avg.\ ranks across all segments. For \texttt{PETRv2}, \texttt{DLS3D} with $a\!=\!15$ outperforms the \texttt{TS} \cite{nazir2026efficient} variants in most metrics, while being on-par w.r.t.\ computational efficiency. For \texttt{StreamPETR}, compared to \texttt{SEPatch3D}, \texttt{DLS3D} with $a\!=\!12$ improves mAP by $2.1\%$ absolute ($52.5\%$ vs.\ $54.6\%$) and NDS by $1.8\%$ absolute ($60.5\%$ vs.\ $62.3\%$), while reducing the active parameters by $42\%$ ($190.6$\,M vs.\ $329.1$\,M), GFLOPs by $17\%$ ($6{,}021$ vs.\ $7{,}249$), and total latency by $20\%$ ($1{,}522$\,ms vs.\ $1{,}909$\,ms). Further, on \texttt{OPEN}~\cite{hou2024open}, \texttt{DLS3D} with $a\!=\!12$ achieves close-by mAP ($57.2\%$ vs.\ $57.5\%$) and NDS ($64.7\%$ vs.\ $64.9\%$), while reducing the active parameters by $41\%$ ($198.5$\,M vs.\ $337.1$\,M), GFLOPs by $17\%$ ($6{,}227$ vs.\ $7{,}457$), and total latency by $19\%$ ($1{,}549$\,ms vs.\ $1{,}902$\,ms).



\subsubsection{Multi-View BEV Semantic Segmentation}
\label{subsubsec:bev_segmentation_results}


In Table \ref{table:sem_seg_high_resolution}, we provide a per-class IoU and mIoU comparison for multi-view BEV semantic segmentation on \texttt{PETRv2} \cite{liu2023petrv2} in dependence on active parameters, GFLOPs, and latencies, measured with a resolution of $928\!\times\!1600$ on $\mathcal{D}^{\mathrm{val}}_{\mathrm{NS}}$ with an \texttt{EVA-02-L} backbone for our proposed method \texttt{DLS3D} vs.\ \texttt{TC} \cite{nazir2026efficient}, and \texttt{ToC3D} \cite{toc3D}. Note that we evaluate \texttt{DLS3D} on multi-view BEV semantic segmentation to assess its generalization beyond object-level detection. Similar to multi-view 3D object detection (cf. Tables \ref{table:low_res_quantitative_results} and \ref{table:high_res_quantitative_results}), \textit{we observe that \texttt{DLS3D} methods achieve the best avg.\ ranks}. Compared to the closely ranked \texttt{TS} with $r\!=\!0.5$, \texttt{DLS3D} with $a\!=\!15$ achieves the same IoU for the \texttt{Driveable~area} class, while maintaining close-by IoUs for \texttt{Lane} ($51.9\%$ vs.\ $52.0\%$) and \texttt{Vehicle} ($47.5\%$ vs.\ $47.8\%$) classes, resulting in a comparable mIoU ($62.1\%$ vs.\ $62.3\%$). At the same time, \texttt{DLS3D} reduces active parameters by $27\%$ ($234.6$\,M vs.\ $320.1$\,M) and total latency by $24\%$ ($3{,}859$\,ms vs.\ $5{,}099$\,ms). \textit{Overall, the results on both multi-view 3D perception tasks demonstrate that \texttt{DLS3D} provides the best efficiency vs.\ performance trade-off.}

%% file: sec/6_conclusions.tex
\section{Conclusions}
\label{sec:conclusions}

In this work, we address the limited inference efficiency of so-far state-of-the-art token selection methods for multi-view 3D perception, as they reduce image tokens but still execute all ViT backbone layers. We propose \texttt{DLS3D}, a similarity-aware dynamic layer selection method that exploits deeper-layer redundancy and executes only task-relevant layers during inference. Across three multi-view 3D object detection methods, \texttt{DLS3D} decreases active parameters by $34\%\ldots42\%$, GFLOPs by $9\%\ldots22\%$, and inference latency (on an \texttt{NVIDIA-GV100} GPU) by $19\%\ldots22\%$ across NuScenes and Argoverse 2 datasets, while being on-par with SOTA token selection methods w.r.t.\ typical metrics. For BEV segmentation, it reduces active parameters by $27\%$ and inference latency by $24\%$ on NuScenes, while being on-par w.r.t.\ the mIoU metric.
